\documentclass[10pt]{article}

\usepackage[utf8]{inputenc}
\usepackage[T1]{fontenc}

\usepackage{epsf}
\usepackage{amsmath}

\allowdisplaybreaks

\usepackage[showframe=false]{geometry}
\usepackage{changepage}

\usepackage{epsfig}
\usepackage{amssymb}

\usepackage{amsthm}
\usepackage{setspace}
\usepackage{cite}
\usepackage{mcite}

\usepackage{algorithmic}  
\usepackage{algorithm}

\usepackage{shadow}
\usepackage{fancybox}
\usepackage{fancyhdr}

\usepackage{color}
\usepackage[usenames,dvipsnames,svgnames,table]{xcolor}
\newcommand{\bl}[1]{\textcolor{blue}{#1}}

\definecolor{mypurple}{rgb}{.4,.0,.5}

\usepackage[hyphens]{url}

\usepackage[colorlinks=true,
            linkcolor=black,
            urlcolor=black,
            citecolor=purple]{hyperref}

\usepackage{breakurl}

\def\y{{\bf y}}

\def\x{{\bf x}}

\def\x{{\mathbf x}}

\def\u{{\bf u}}

\def\x{{\bf x}}
\def\y{{\bf y}}
\def\z{{\bf z}}
\def\q{{\bf q}}

\def\c{{\bf c}}

\def\h{{\bf h}}

\def\bg{\bar{\g}}

\def\cH{{\mathcal H}}
\def\cG{{\mathcal G}}

\def\be{\begin{equation}}
\def\ee{\end{equation}}
\def\ba{\left[\begin{array}}
\def\ea{\end{array}\right]}

\def\u{{\bf u}}

\def\x{{\bf x}}
\def\y{{\bf y}}
\def\z{{\bf z}}
\def\q{{\bf q}}

\def\c{{\bf c}}

\def\p{{\bf p}}

\def\1{{\bf 1}}

\def\g{{\bf g}}
\def\0{{\bf 0}}

\def\mR{{\mathbb R}}
\def\mN{{\mathbb N}}
\def\mE{{\mathbb E}}
\def\mS{{\mathbb S}}
\def\mP{{\mathbb P}}

\def\lp{\left (}
\def\rp{\right )}

\def\y{{\bf y}}

\def\x{{\bf x}}

\def\x{{\mathbf x}}

\def\u{{\bf u}}

\def\x{{\bf x}}
\def\y{{\bf y}}
\def\z{{\bf z}}
\def\q{{\bf q}}

\def\c{{\bf c}}

\def\h{{\bf h}}

\def\cH{{\cal H}}

\def\be{\begin{equation}}
\def\ee{\end{equation}}
\def\ba{\left[\begin{array}}
\def\ea{\end{array}\right]}

\def\u{{\bf u}}

\def\x{{\bf x}}
\def\y{{\bf y}}
\def\z{{\bf z}}
\def\q{{\bf q}}

\def\c{{\bf c}}

\def\p{{\bf p}}

\def\({\left (}
\def\){\right )}

\def\1{{\bf 1}}

\def\q{{\bf q}}

\def\g{{\bf g}}
\def\0{{\bf 0}}

\def\cX{{\mathcal X}}
\def\cY{{\mathcal Y}}

\def\cL{{\mathcal L}}

\usepackage{xcolor}
\usepackage{color}

\definecolor{darkgreen}{rgb}{0, 0.4,0}

\definecolor{purplebrown}{rgb}{0.5,0.1,0.6}

\definecolor{ultclupcol}{rgb}{0.1,0.5,0.5}

\definecolor{mytrycolor}{rgb}{0.5,0.7,0.2}

\definecolor{ultclupcola}{rgb}{.5,0,.5}

\definecolor{shadebrown}{rgb}{0.1,0.1,0.9}
\definecolor{lightblue}{rgb}{0.2,0,1}

\usepackage{fancybox}
\usepackage{graphicx}
\usepackage{epstopdf}
\usepackage{epsfig}
\usepackage{wrapfig}
\usepackage{subfigure}

\usepackage{xcolor}
\usepackage{tcolorbox}
\tcbuselibrary{skins}

\newtcbox{\xmybox}{on line,
arc=7pt,
before upper={\rule[-3pt]{0pt}{10pt}},boxrule=0pt,
boxsep=0pt,left=6pt,right=6pt,top=0pt,bottom=0pt,enhanced, coltext=blue, colback=white!10!yellow}

\newtcbox{\xmyboxa}{on line,
arc=7pt,
before upper={\rule[-3pt]{0pt}{10pt}},boxrule=0pt,
boxsep=0pt,left=6pt,right=6pt,top=0pt,bottom=0pt,enhanced, colback=white!10!yellow}

\newtcbox{\xmyboxb}{on line,
arc=7pt,
before upper={\rule[-3pt]{0pt}{10pt}},boxrule=1pt,colframe=darkgreen!100!blue,
boxsep=0pt,left=6pt,right=6pt,top=0pt,bottom=0pt,enhanced, colback=white!10!yellow}

\newtcbox{\xmyboxc}{on line,
arc=7pt,
before upper={\rule[-3pt]{0pt}{10pt}},boxrule=.7pt,colframe=blue!100!blue,
boxsep=0pt,left=6pt,right=6pt,top=0pt,bottom=0pt,enhanced, coltext=blue, colback=white!10!yellow}

\newtcbox{\xmytboxa}{on line,
arc=7pt,
before upper={\rule[-3pt]{0pt}{10pt}},boxrule=.0pt,colframe=pink!50!yellow,
boxsep=0pt,left=6pt,right=6pt,top=0pt,bottom=0pt,enhanced, coltext=white, colback=blue!40!red}

\newtcbox{\xmytboxb}{on line,
arc=7pt,
before upper={\rule[-3pt]{0pt}{10pt}},boxrule=.0pt,colframe=pink!50!yellow,
boxsep=0pt,left=6pt,right=6pt,top=0pt,bottom=0pt,enhanced, coltext=white, colback=white!40!green}

\makeatletter
\newcommand\subsubsubsection{\@startsection{paragraph}{4}{\z@}{-2.5ex\@plus -1ex \@minus -.25ex}{1.25ex \@plus .25ex}{\normalfont\normalsize\bfseries}}
\newcommand\subsubsubsubsection{\@startsection{subparagraph}{5}{\z@}{-2.5ex\@plus -1ex \@minus -.25ex}{1.25ex \@plus .25ex}{\normalfont\normalsize\bfseries}}
\makeatother

\newtheorem{theorem}{Theorem}

\newtheorem{corollary}{Corollary}

\begin{document}

\begin{singlespace}

\title {Capacity of dreaming Hopfield dynamics -- an RDT view   
}
\author{
\textsc{Mihailo Stojnic
\footnote{e-mail: {\tt flatoyer@gmail.com}} }}
\date{}
\maketitle

\centerline{{\bf Abstract}} \vspace*{0.1in}

In \cite{Hop82}, Hopfield introduced auto-associative memories and famously predicted that the memory retrieval capacity -- the ratio of the number of reliably stored random binary patterns, $m$, and their length, $n$, $\alpha=\lim_{n\rightarrow\infty}\frac{m}{n}\approx 0.14$. In this paper, we consider dreaming Hopfield dynamics \cite{FachechiAB19,AgliariABF19,Dotsenko95,DotTir91,DotYD91}, where the coupling Hopfield-Hebbian matrix is modified via a reinforced pseudo-inverse controlled by a single parameter $t$ to: (i) maintain/resemble Hebbian associative structure; and (ii) allow for an increase in capacity up to the theoretical limit of $\alpha=1$ while preserving excellent robustness properties. To precisely analyze this dreaming dynamics, we introduce a generic Random Duality Theory (RDT) framework and utilize its first lifting level to obtain capacity estimates (for any $t>0$) that closely follow those from \cite{FachechiAB19,AgliariABF19,DotYD91} based on the replica symmetric (RS) ansatz.

We supplement our theoretical RDT results with numerical simulations and observe remarkable agreement between the two for any $t$ and $n=4000$. Simulated key RDT parameters typically fall within a relative error of $\sim 10^{-5}$ from theoretical predictions, suggesting that further improvements on higher lifting levels may be insignificant.

We particularly address two critical regimes: (\emph{i}) $t\rightarrow 0$ and (\emph{ii}) $t\rightarrow \infty$ (corresponding to the continuous absence/presence of dreaming). For $t\rightarrow 0$, numerical evaluations on the second lifting level give a capacity estimate of $\alpha\approx 0.1382$, which precisely matches the results for plain Hopfield-Hebbian dynamics from \cite{Stojnichebhop24,SteKuh94},  reaffirming that no significant corrections on higher lifting levels are to be expected. Taking $t=200$ as a $t\rightarrow\infty$ emulation, we uncover that a probabilistic modification of the capacity exhibits a very sharp numerical phase transition around $\alpha\approx 1.06$. This aligns closely with the first lifting level RDT estimate of $\alpha\approx 1.0595$, suggesting that (at least for finite, reasonably small $n$) basins of attraction may still exist even for $\alpha > 1$.

\vspace*{0.25in} \noindent {\bf Index Terms: Dreaming Hopfield dynamics capacity; Random duality theory}.

\end{singlespace}

\section{Introduction}
\label{sec:back}

In his famous paper \cite{Hop82}, Hopfield introduced auto-associative memories relying on the following paradigm: if one starts a sequential dynamics in a stored pattern vicinity, the presence of the so-called basins of attraction will prevent dynamic escape, effectively allowing for proper pattern retrieval. The overall effectiveness of the memory is characterized by its \emph{capacity}, defined as the largest ratio $\alpha=\frac{m}{n}$ (where $m$ is the number of patterns and $n$ is the size/length of each pattern) for which proper retrieval is possible.

As a fundamental feature of machine learning systems, associative memory retrieval capacity has been the subject of intensive study over the last four decades. The early Hopfield estimate predicting $\alpha\approx 0.14$ has been analytically confirmed on multiple occasions \cite{Stojnichebhop24,SteKuh94,AmiGutSom85} and is in excellent agreement with numerical simulations of the underlying dynamics. In this paper, we focus on modifications that allow for a further increase in capacity, particularly those that maintain at least some of the biologically plausible Hebbian associative cognitive properties.

\subsection{Relevant prior work}
\label{sec:prior}

In \cite{Hebb49}, Hebb introduced an associative learning principle as a way of modeling cognitive thinking. Hopfield later associated a simple sequential dynamics to such models \cite{Hop82} with a remarkable convergence property (for earlier spin-glass neural network forms, see, e.g., \cite{PasFig77}). Namely, the dynamics quickly reaches either one of the $n$-dimensional stored binary patterns or gets trapped in its close vicinity. Provided that the number of stored patterns is sufficiently low, they can be viewed as stable and surrounded by sizable basins of attraction, allowing for reliable retrieval.

These algorithmic observations were supplemented with theoretical justifications. Working with independent patterns and relying on a Gaussian noise argument, \cite{Hop82} showed that (with probability approaching 1 as $n\rightarrow \infty$) the maximal number of reliably stored patterns -- the associative memory capacity -- is almost linear in $n$, with $m\approx \frac{n}{2\log(n)}$. Even more remarkably, \cite{Hop82} observed that full linear capacity scaling ($m\sim n$) is achievable if one tolerates a small fraction of errors in the retrieved patterns. The Gaussian noise arguments precisely identified that a ratio of $\alpha\triangleq \lim_{n\rightarrow \infty}\frac{m}{n}\approx 0.14$ is achieved with only $0.4\%$ errors. To this day, these developments remain among the most important analytical results in neural networks.

Because Hopfield's predictions were remarkably precise and practically indistinguishable from dynamics simulations, substantial research across related topics followed over the last four decades. We discuss below the key developments most relevant to our work. Since random data is of primary interest throughout this paper, we omit repeatedly stating that results hold with high probability as $n\rightarrow \infty$. Additionally, we use ``capacity'' interchangeably to denote the maximal number of patterns $m$ and the maximal ratio $\alpha=\frac{m}{n}$.

\vspace{.15in}

\noindent \textbf{\underline{\emph{Hopfield-Hebbian model:}}} We separately discuss exact and approximate pattern retrievals.
\vspace{.05in}

\underline{\emph{Exact retrieval:}} Replica methods (with replica symmetry (RS) ansatz) were used \cite{AmiGutSom85} to obtain that $m\approx \frac{n}{2\log(n)}$ patterns suffice for exact retrieval. The sublinear exact retrieval scaling of \cite{Hop82, AmiGutSom85} was rigorously matched in \cite{MPRV87}. \cite{AmiGutSom85}'s RS estimate $\frac{n}{2\log(n)}$ was established as a rigorous lower bound in \cite{FST00}. An extension of \cite{MPRV87}'s results was presented in \cite{KomPat88}, where it was shown that there is a nonzero basin of attraction around patterns. \cite{MPRV87} also presented strong numerical evidence that exact retrieval is likely impossible unless $m$ scales stronger than $\sim \frac{n}{\log(n)}$, which practically reaffirmed Hopfield's prediction that for linear scaling $m\sim n$ one might need to tolerate a small fraction of errors in retrieved patterns.

\underline{\emph{Approximate retrieval:}} As stated above, Hopfield's arguments predicted $\alpha \triangleq \lim_{n \rightarrow \infty} \frac{m}{n} \approx 0.14$ as the threshold for approximate retrieval. They also put forth the existence of a basin of attraction around stored patterns. The follow-up literature treated two types of such basins: (i) the AGS basin \cite{AmiGutSom85}, and (ii) the NLT basin \cite{Newman88,Louk94,Louk94a,Louk97}.

Utilizing replica methods (with RS ansatz), \cite{AmiGutSom85} predicted that Hopfield-Hebbian dynamics converges to a local energy (objective) minimum within the (AGS) basin of attraction provided that $\alpha \approx 0.137906$. \cite{AmiGutSom85}'s additional prediction -- that corrections induced by further replica symmetry breaking (RSB) may not be substantial -- was confirmed in \cite{SteKuh94}, where marginally better estimates of $\alpha \approx 0.138186$ and $\alpha \approx 0.138187$ were obtained with 1RSB and 2RSB ansatz, respectively. The AGS basins were analyzed in \cite{FST00}, where an estimate of $\alpha \geq 0.113$ was obtained, and in \cite{Stojnichebhop24}, where both RS and 1RSB estimates from \cite{AmiGutSom85,SteKuh94} were matched via fully lifted RDT.

Studies of the NLT basin \cite{Newman88,Louk94,Louk94a,Louk97} require that, in addition to the presence of the energy well around patterns, the local energy maximum within the well must not be lower than the energy value achieved by the pattern itself. Given the more restrictive nature of the NLT basin, its associated capacity estimates are automatically lower bounds on the AGS estimates. The initial NLT capacity estimate of $\alpha \geq 0.056$ from \cite{Newman88} was first improved to $\alpha \geq 0.071$ in \cite{Louk94,Louk94a}, and then to $\alpha \geq 0.08$ in \cite{Tal98}. Most recently, \cite{Stojnichebhop24} obtained first and second lifting level RDT estimates of $\alpha \approx 0.1295$ and $\alpha \approx 0.1298$, respectively.

\vspace{.15in}

\noindent \textbf{\underline{\emph{Deviations from Hopfield-Hebbian model:}}} Various deviations from the classical Hopfield-Hebbian model have been proposed over the last several decades as well. We split them into two groups: (\emph{i}) models that allow for a substantial capacity increase but tolerate a significant departure from presumably biologically natural Hebbian cognitive association; and (\emph{ii}) models that attempt to provide solid capacity improvement while still maintaining as much of a Hebbian association structure as possible.

\underline{\emph{(i) Strong conceptual deviation:}}  If one allows a complete (or almost complete) circumventing of Hebbian learning principles, the capacity can grow well beyond linear $n$ scaling. An elegant way of circumventing the Hebbian rule proceeds as follows: First, one observes that for standard Hebbian association, the objective function is quadratic (i.e., a polynomial of degree 2). One then notes that an objective based on any overlap power $p$ can be utilized instead. Moreover, it can be shown that in such situations, the exact and approximate retrieval capacities scale as $m \sim \frac{n^{p-1}}{\log(n)}$ and $m \sim n^{p-1}$, respectively \cite{GarMult87,AAAABGLP23,KroHop16}. Clearly, for $p=2$, one recovers the aforementioned linear or close-to-linear scalings. However, for general $p$, these capacity scalings are significantly stronger than linear ones and can grow virtually without bound as $p$ increases. Furthermore, moving even further from Hebbian association to rely on exponential interactions allows for exponential capacity growth \cite{DHLUV17,Rametal21,Vasetal17,LucMez24}.

\underline{\emph{(ii) Moderate conceptual deviation:}} Closer to our work are models that -- while different from classical Hopfield-Hebbian architectures -- do not deviate significantly from them. An excellent set of results in this direction was obtained in \cite{GalZac25} by considering vector Hopfield models. Specifically, \cite{GalZac25} demonstrates that increasing network connectivity allows these models to achieve fairly high capacity while still relying on a vector variant of the Hebbian learning principle (for similar vector spin Hopfield models, see also \cite{NicDN25}).

The work most closely related to ours involves models based on dreaming Hopfield dynamics, as studied in \cite{FachechiAB19,AgliariABF19,Dotsenko95,DotTir91,DotYD91,KanterSomp87,PlaSS95,PlaSem92,PerGD85}. These models fully preserve the vector of linear overlaps from the original Hopfield-Hebbian structure. However, instead of restricting these overlaps to quadratic forms with a diagonal identity matrix, they allow for more general quadratic interactions. Consequently, non-diagonal -- and potentially pattern-dependent -- quadratic form matrices are permitted. Pseudo-inverse coupling matrix modifications \cite{FachechiAB19,AgliariABF19,DotTir91,DotYD91,KanterSomp87,PerGD85} have been of particular interest in this area.

In \cite{FachechiAB19,AgliariABF19}, a compelling parallel is drawn between Hopfield-like models and the rapid eye movement (REM) and slow-wave (SW) sleep phases \cite{StickHFF01,DiekBorn10,AndrillonPLK17,Hopfield83,CrickMitch83}. Specifically, \cite{FachechiAB19} highlights connections between the REM phase and neural network (NN) forgetting \cite{Parisi86,SuttonBar2018,KaelLM96}, as well as between the SW phase and NN reinforcement concepts \cite{PatonBMS06,DayanBall02,HopFP83,WimHen95}. Noting that these processes are typically studied separately, \cite{FachechiAB19} proposed a unified approach to model both simultaneously. Utilizing the replica symmetry (RS) ansatz, \cite{FachechiAB19,AgliariABF19} show that the resulting retrieval capacity matches that of unlearning-only models \cite{Dotsenko95,DotTir91,DotYD91}, which themselves represent continuous limits of the local pattern-mixture erasing methods in \cite{PlaSem92}. Furthermore, by combining reinforcement and removal, \cite{FachechiAB19,AgliariABF19} achieved favorable critical temperature scaling (absent in purely removal-oriented models \cite{DotYD91}), expanded the retrieval region of the underlying phase diagram, and demonstrated robust retrieval properties.

The improvement in retrieval capacity achieved in \cite{FachechiAB19,AgliariABF19,Dotsenko95,DotTir91,DotYD91} is significant. It increases monotonically with the key duration parameter $t$ of the sleeping/dreaming phase, reaching $\alpha \approx 1.07$ as $t \rightarrow \infty$ -- slightly exceeding the theoretical prediction of $1$ given in \cite{Gar88}. While \cite{FachechiAB19,AgliariABF19,DotYD91} rely on the RS ansatz, \cite{DotTir91} indicates that these models actually require replica symmetry breaking (RSB), which likely accounts for the slight discrepancy in limiting capacity ($\approx 1.07$ versus $1$).

A major advantage of these dreaming models is that they fully preserve the Hopfield-Hebbian structure during the awake phases. They effectively emulate human sleep and dreaming functions while retaining standard Hebbian associations during wakefulness.

Building on these insights, \cite{FachechiAB19} proposed an algorithmic strategy that closely aligns with analytical retrieval predictions. Inspired by \cite{FachechiAB19}, \cite{SerBNCMCRT25} introduced the \emph{Daydreaming} algorithm, demonstrating that it also significantly enhances retrieval capacity (for generalizations related to biased patterns, see \cite{DoiORT26}). Crucially, the operations in \cite{SerBNCMCRT25} are local (i.e., executable on a single neuron), making them more biologically plausible. This contrasts with most pseudo-inverse-based models, which lack locality or achieve it only at the expense of vanishing attraction basins or heavy algorithmic tuning. Further discussion on the role of locality can be found in, e.g., \cite{Christos96,Marinari19} (where local rules are present without capacity improvements over standard Hopfield-Hebbian models) and in, e.g., \cite{AglAAF23,BenedettiCMM24,BenedettiVMRZ22} (which explore various local and non-local algorithmic extensions). Finally, the Storkey rule \cite{Storkey97,StorkeyV99} offers a trade-off, balancing locality with the large attraction basins characteristic of classical Hopfield-Hebbian models.

\vspace{.15in}

\noindent \textbf{\underline{\emph{Correlated/noisy patterns:}}} A large majority of the above works focus on a simplified scenario involving independent patterns, which provides useful intuition for understanding complex neural network structures. However, addressing non-idealized scenarios remains highly relevant both theoretically and practically. In realistic contexts, patterns are often correlated due to noise or underlying data redundancy and heterogeneity. Furthermore, modeling some of key machine learning tasks -- such as disentanglement, sequence retrieval, categorization, and generalization -- often requires moving beyond idealized patterns \cite{BranchAre92, LeuzziPRT22, Alemanno23, AglABSRF25, Kalaj25}.

Significant progress has been made in this area over the past several years. A particularly successful line of work focuses on archetype/example patterns, where each ground truth pattern (an ``archetype'') is expanded into a set of $M$ slightly, independently perturbed versions (``examples''). Theoretical analysis of these models is considerably more challenging than in the uncorrelated case, rendering traditional statistical mechanics replica techniques difficult to apply.

An alternative spectral approach was proposed in \cite{AglMFV26, AglLF24}. Specifically, \cite{AglMFV26} combines a spectral fragmentation concept -- similar to the motivation behind BBP spiked model phase transitions \cite{BBP05} -- with replica methods to yield an explicit, single-line approximate characterization of how correlation impacts retrieval capacity. More recently, an approach based on Random Duality Theory (RDT) was introduced in \cite{Stojnichophebnoise26}. These results demonstrate that the spectral characterization in \cite{AglMFV26} indeed provides an excellent capacity approximation in weakly correlated regimes. \cite{Stojnichophebnoise26} also closed the gap in the highly correlated regimes where spectral methods slightly deviate from the performance achieved by the practical sequential dynamics.

\subsection{Our contributions}
\label{sec:contrib}

In this paper we consider dreaming Hopfield dynamics where the coupling matrix is modified via inverse of a regularized appropriately scaled pattern correlation matrix. As in \cite{FachechiAB19,AgliariABF19,Dotsenko95,DotTir91,DotYD91},  a single parameter $t>0$ is used to control all scalings associated with coupling matrix. The very same parameter in a way models the length of sleepin/dreaming phase. Consequently $t\rightarrow 0$ corresponds to network being awake which practically matches the classical Hopfield-Hebbian model. On the other hand $t\rightarrow \infty$ corresponds to the fully dreaming network where one expects the largest capacity increasing effect.

To analyze retrieval dynamics, we design a generic RDT based framework (see Sections \ref{sec:mathsetup} and \ref{sec:randlincons}). Utilizing framework's first lifting level, we obtain for any $t>0$ capacity estimates that closely follow those from \cite{FachechiAB19,AgliariABF19,DotYD91} (see Section \ref{sec:firstlev} and Figure \ref{fig:fig1}). In particular, we also find that as $t\rightarrow \infty$, $\alpha\approx 1.07$. Moreover, we obtain that for $t\rightarrow 0$, $\alpha\approx 0.1379$ which identically matches classical Hopfield-Hebbian model estimates from \cite{Stojnichebhop24,SteKuh94,AmiGutSom85}.

Implementing higher lifting levels is numerically very challenging. To get a feeling what type of corrections one might expect, we conducted the underlying second lifting level numerical evaluations for $t=0$ regime and obtained $\alpha\approx 0.1382$ which matches the corresponding second level RDT estimates obtained in \cite{Stojnichebhop24} for classical Hopfield-Hebbian model (see Section \ref{sec:seclev} and Figure \ref{fig:fig5}). Second lifting level implementations for larger $t$ are significantly harder. However, based on the results obtained for $t=0$, one might be tempted to believe that no substantial further corrections are expected.

We also supplement the theoretical characterizations with numerical simulations. Running the dynamics  for reasonably small problem dimensions ($n=4000$), we found an excellent agreement between simulations and theory in the entire $t\in[0,\infty)$ range. In particular, simulated key RDT parameters as well as the energy objectives are typically within a relative error  $\sim 10^{-5}$ from the theoretical predictions, which in a way confirms theoretical expectation that corrections on higher lifting levels might be insignificant (see Figure \ref{fig:fig3} and Tables \ref{tab:tab1}-\ref{tab:tab3}). While this is perhaps expected for smaller $t$ values (Table \ref{tab:tab1}), it might be somewhat paradoxical for larger $t$. In particular, we found that for $t=200$ and $\alpha=1.04$ (well above presumed $\alpha=1$ limit), one still continues to have excellent agreement between the theory and simulations, provided that simulations are interpreted in a certain way. Namely, introducing $p_{succ}$ as a likelihood that dynamics converges close to one of the patterns, we found that if we start in a sufficient pattern  vicinity (say, we start in a neuronal stat that has $0.998$ overlap with one of the given patterns) then with probability $p_{succ}\approx 0.99$ the dynamics indeed remains in vicinity of the stored pattern (and, in fact, approaches much closer to it). Moreover, for $t=200$, we also found that such probabilistic variant of the capacity has very sharp numerical phase transition around $\alpha\approx 1.06$ which is in a remarkable agreement with the first lifting level RDT estimate $\alpha\approx 1.0595$ (see Figure \ref{fig:fig4}). While this could be an artifact that happens for finite dimensions and does not extrapolate to $n\rightarrow\infty$ (assumed in theoretical analyses), it is nonetheless an interesting phenomenon. It basically states (at least for finite, reasonably small, $n$) that basins of attraction may exist even for $\alpha > 1$, but they do get smaller as $t$ increases.

\section{Mathematical setup}
 \label{sec:mathsetup}

We consider statistical dreaming Hopfield setup \cite{FachechiAB19,AgliariABF19,Dotsenko95,DotTir91,DotYD91,KanterSomp87,PlaSS95,PlaSem92,PerGD85}. For $\mS_H^n\triangleq\left \{-\frac{1}{\sqrt{n}},\frac{1}{\sqrt{n}}\right \}^n$ and a real scalar $t>0$, we take $m$ independent uniformly random binary patterns $\bg^{(i)}\in \sqrt{n}\mS_H^n,i=1,2,\dots,m,$   and  set
\begin{eqnarray}
 \bar{G}\triangleq \begin{bmatrix}
               \lp\bg^{(i)}\rp^T \\ \lp\bg^{(i)}\rp^T \\ \vdots \\ \lp\bg^{(i)}\rp^T
             \end{bmatrix}
\quad \mbox{ and } \quad
 \cG\triangleq  (1+t) \bar{G}^T \lp I+\frac{t}{n} \bar{G}\bar{G}^T\rp^{-1} \bar{G}. \label{eq:ex0b0}
\end{eqnarray}
It is useful to observe that $\lim_{t\rightarrow 0} \cG =\bar{G}^T\bar{G} $ which corresponds to the standard Hopfield-Hebbian model \cite{Hop82,AmiGutSom85}, whereas $\lim_{t\rightarrow \infty} \cG = I$ which corresponds to the scenario considered in  \cite{KanterSomp87}. In other words, one may think that $\cG$ in a way interpolates between models from \cite{Hop82,AmiGutSom85,KanterSomp87}. 

Excellent features of such an interpolating property are recognized in \cite{FachechiAB19,AgliariABF19}. In particular, \cite{FachechiAB19} distinguishes two different subvariants: 
\begin{equation}\label{eq:modsubvar}
 \cG^{(1)} =  (1+t) \bar{G}^T  \bar{G},\quad  \mbox{and}\quad   \cG^{(2)} \triangleq \bar{G}^T \lp I+\frac{t}{n} \bar{G}\bar{G}^T\rp^{-1} \bar{G}.
\end{equation}
The first one is associated with the reinforcement and the second with the remotion dreaming phase.
Moreover, the second one corresponds to unlearning models of \cite{Dotsenko95,DotTir91,DotYD91} which are continuous limits of local approaches toward erasing so-called unwanted pattern mixtures \cite{PlaSem92}. Clearly, $\cG^{(1)} =  (1+t) \bar{G}^T  \bar{G}$ is $(1+t)$ scaled classical Hopfield-Hebbian model. Such a scaling does not change the retrieval capacity. However, as \cite{FachechiAB19} recognized, it favorably impacts robustness properties as it reshapes the underlying statistical mechanics phase diagram through a $(1+t)$ rescaling of critical temperature.

As demonstrated in \cite{DotTir91,DotYD91,FachechiAB19}, the regularized pseudo-inverse, i.e. $\cG^{(2)}$, allows for a substantial increase in  retrieval capacity. At the same time, favorable critical temperatures in models governed solely by $\cG^{(2)}$ shrink by $(1+t)$ factor reflecting  potentially negatively on the retrieval robustness. This is ultimately remedied in \cite{FachechiAB19} through a proposed combination of both models and eventual utilization of $\cG$ for which one simultaneously achieves both large capacity increase and excellent robustness.

\subsection{Sequential dynamics and role of objective landscape}
 \label{sec:seqdyn}

Starting with a binary vector $\sqrt{n}\bar{\x}(0)\in \mS_H^n$, one associates with the neuronal couplings $\cG$ behavior of the following dreaming Hopfield sequential dynamics 
\begin{eqnarray}
\bar{\x}_i(k+1)= \frac{1}{\sqrt{n}}\mbox{sign}\lp\sum_{j=1,j\neq i}^{n}\cG_{i,j}\bar{\x}_j(k)\rp. \label{eq:ex0a0}
\end{eqnarray}
Studying properties of the above dynamics is the key topic of the paper. Throughout the paper, $\cG_{i,j}$ stands for the $ij$-th component of $\cG$ and $\cG_{i,:}$ for the $i$-th row of $\cG$. Analogously, $\bar{\x}_j(k)$ stands for the $j$-th component of $\bar{\x}(k)$  (the very same notational convention will apply to any other matrix or vector as well). 

Studying the above dynamics is typically facilitated if one further associates to it the following objective or cost function
\begin{eqnarray}
\cH(\x)\triangleq-\x^T\cG\x. \label{eq:ex0a1}
\end{eqnarray}
It is then not that difficult to see that the dynamics actually converges to a local minimum of $\cH(\x)$. Let $\bar{\x}$ be the converging point, i.e., let
\begin{eqnarray}
\bar{\x}=\lim_{t\rightarrow \infty} \bar{\x}(t). \label{eq:ex0a2}
\end{eqnarray}
Associating with $\bar{\x}$ the corresponding local energy minimum 
\begin{eqnarray}
\cH(\bar{\x})=-\bar{\x}^T\cG\bar{\x}, \label{eq:ex0a3}
\end{eqnarray}
one observes
\begin{eqnarray}
\cH(\bar{\x})\leq \min_{\|\x-\bar{\x}\|_2=\frac{2}{\sqrt{n}},\x\in S_H^n} -\x^T\cG\x. \label{eq:ex0a4}
\end{eqnarray}
For $t\rightarrow 0$, one then notes that the above matches the standard Hopfield retrieval mechanism. Namely, provided that patterns are sufficiently orthogonal and that $\bar{\x}(0)$ is not far away (in Hamming distance) from all patterns, $\bar{\x}$  may exactly or approximately match one of the stored patterns, i.e., it may happen that $\bar{\x}^T\bg^{(i)}=1$ or $\bar{\x}^T\bg^{(i)}=1-2\delta$, for a small $\delta>0$ \cite{Hop82,AmiGutSom85,MPRV87,FST00,Stojnichebhop24}. The very same logic extends to the so-called dreaming scenario of interest here characterized  (not only by $t\rightarrow 0$, but also) by any $t>0$  \cite{FachechiAB19,AgliariABF19,Dotsenko95,DotTir91,DotYD91,KanterSomp87,PlaSS95,PlaSem92,PerGD85}. As stated above, one of two key (beneficial) differences, is that the critical ratio $m/n$ for which this is possible strongly depends on (and is an increasing function of) the dreaming parameter $t$. The main topic of the remaining portions of the paper is a precise analytical characterization of this dependence.

\subsection{Dreaming dynamics capacity}
 \label{sec:agsbasin}

We consider the co-called AGS basin of attraction \cite{AmiGutSom85}. It precisely matches the above logic associated with the dynamics convergence to a local optimum of the energy objective. 

Without loss of generality, we take $\bg^{(1)}=\frac{\1}{\sqrt{n}}$ as the targeted pattern to be retrieved. Following \cite{AmiGutSom85} (see also \cite{Stojnichebhop24,Stojnichophebnoise26}), for any fixed $t>0$ we define the capacity of dynamics (\ref{eq:ex0a0}), $\alpha(t)$, as the maximal $\alpha\triangleq \lim_{n\rightarrow\infty} \frac{m}{n}$ such that for a (small) $\delta>0$
\begin{eqnarray}
\hat{\x}^{(AGS)}(\delta) \triangleq \mbox{arg min}_{\|\x-\bg^{(1)}\|_2^2=4\delta,\x\in S_H^n} -\x^T\cG\x. \label{eq:ex0a5}
\end{eqnarray}
and
\begin{eqnarray}
\cH(\bar{\x}) \leq  \min \lp \cH(\bg^{(1)}), \cH(\hat{\x}^{(AGS)}(\delta))  \rp. \label{eq:ex0a6}
\end{eqnarray}
Let
\begin{eqnarray}
\xi_1(\delta) 
& \triangleq & \lim_{n\rightarrow\infty}\frac{1}{n}\min_{\|\x-\bg^{(1)}\|_2^2=4\delta,\x\in S_H^n} -\x^T\cG\x
\nonumber \\
& = & (1+t)\lim_{n\rightarrow\infty}\frac{1}{n}\min_{\|\x-\bg^{(1)}\|_2^2=4\delta,\x\in S_H^n} -\x^T \bar{G}^T \lp I+\frac{t}{n} \bar{G}\bar{G}^T\rp^{-1} \bar{G}
\x
. 
\label{eq:ex0a9}
\end{eqnarray}
We then observe the following
\begin{eqnarray}
\xi_1(\delta) 
 & = & (1+t)\lim_{n\rightarrow\infty}\min_{\|\x-\bg^{(1)}\|_2^2=4\delta,\x\in S_H^n,\y}
 \lp \frac{2}{\sqrt{n}}\y^T \bar{G}
\x + \y^T\lp I+\frac{t}{n} \bar{G}\bar{G}^T\rp\y \rp
\nonumber \\
 & = & (1+t)\lim_{n\rightarrow\infty}  \min_{\|\x-\bg^{(1)}\|_2^2=4\delta,\x\in S_H^n,\y}
 \lp \frac{2}{\sqrt{n}}\y_1 \lp \bar{\g}^{(1)}\rp^T\x 
+\frac{2}{\sqrt{n}}\y_{2:m}^T \bar{G}_{2:m,:}
\x + \y^T\lp I+\frac{t}{n} \bar{G}\bar{G}^T\rp\y \rp
. \nonumber \\
\label{eq:ex0a9a0}
\end{eqnarray}
After setting
\begin{eqnarray}
\y^T \bar{G}\bar{G}^T \y  = \y_1\bar{\g}^{(1)} +\z
\quad \mbox{with} \quad  \tilde{G}^T \tilde{\y}=\z,   
 \quad  \tilde{G} = G_{2:m}, \quad \mbox{and} \quad \tilde{\y}=\y_{2:m}.
\label{eq:ex0a9a1}
\end{eqnarray}
one further rewrites (\ref{eq:ex0a9a0}) as
\begin{eqnarray}
\xi_1(\delta) 
   =  (1+t)\lim_{n\rightarrow\infty} \min_{\x\in S_H^n,\y_1,\tilde{\y},\z}
   & & 
 \lp 2\y_1 (1-2\delta)
+ \frac{2}{\sqrt{n}}\z^T
\x + \y_1^2 +  \|\tilde{\y}\|_2^2 + \frac{t}{n} \| \y_1\bar{\g}^{(1)} +\z \|_2^2 \rp
\nonumber \\
\mbox{subject to}  & & 
\|\x-\bg^{(1)}\|_2^2=4\delta 
\nonumber \\
& &  
\tilde{G}^T \tilde{\y} =\z .
\label{eq:ex0a9a2}
\end{eqnarray}
Writing Lagrangian gives
\begin{align}
 \cL 
 &=  
  2\y_1 (1-2\delta)
+\frac{2}{\sqrt{n}}\z^T
\x + \y_1^2 +  \|\tilde{\y}\|_2^2 +  \frac{t}{n} \| \y_1\bar{\g}^{(1)} +\z \|_2^2 
+ \nu \lp \frac{\x^T\bg^{(1)}}{\sqrt{n}}- (1-2\delta) \rp
+ \tilde{\nu}_x^T \tilde{G}^T \tilde{\y} -\tilde{\nu}^T_x \z 
\nonumber \\
 &=  
  2\y_1 (1-2\delta)
+ \frac{1}{\sqrt{n}}\lp 2\z^T + \nu\lp\bar{\g}^{(1)}\rp^T \rp
\x + \y_1^2 +  \|\tilde{\y}\|_2^2 +  \frac{t}{n}\| \y_1\bar{\g}^{(1)} +\z \|_2^2 
- \nu (1-2\delta) 
+ \tilde{\nu}_x^T \tilde{G}^T \tilde{\y} -\tilde{\nu}^T_x \z 
,\nonumber \\
\label{eq:ex0a9a3}
\end{align}
and
\begin{eqnarray}
\xi_1(\delta) 
   =  (1+t)\lim_{n\rightarrow\infty}   
    \min_{\x\in S_H^n,\y_1,\tilde{\y},\z} \max_{\nu,\tilde{\nu}_x}
\cL.
\label{eq:ex0a9a4}
\end{eqnarray}
Writing Lagrangian gives
\begin{eqnarray}
\cL_1 & = & \min_{\x\in\mS_H^n} \cL 
\nonumber \\
&  = & 
  2\y_1 (1-2\delta)
- \frac{1}{n}\left | 2\z^T + \nu\lp\bar{\g}^{(1)}\rp^T \right |
 + \y_1^2 +  \|\tilde{\y}\|_2^2 +  \frac{t}{n}\| \y_1\bar{\g}^{(1)} +\z \|_2^2 
- \nu (1-2\delta) 
+ \tilde{\nu}_x^T \tilde{G}^T \tilde{\y} -\tilde{\nu}^T_x \z 
.\nonumber \\
\label{eq:ex0a9a5}
\end{eqnarray}
Combining (\ref{eq:ex0a9a4}) and (\ref{eq:ex0a9a5}) with strong duality gives
\begin{eqnarray}
\xi_1(\delta) 
   =  (1+t)\lim_{n\rightarrow\infty} \min_{\y_1,\tilde{\y},\z} \max_{\nu,\tilde{\nu}_x}
\cL_1.
\label{eq:ex0a9a6}
\end{eqnarray}
For any $t>0$, one then defines the dreaming Hopfield dynamics (\ref{eq:ex0a0}) capacity as
 \begin{equation}
\alpha_c(t)  \triangleq  \max \{\alpha |\hspace{.08in} \exists \delta, \,\, \delta_u>\delta >\delta_1>0, \lim_{n\rightarrow\infty}
\mP_{\tilde{G}}\lp \xi_1(\delta_1)\leq \min( \xi_1(0),\xi_1(\delta))\rp\longrightarrow 1\}
\quad \mbox{ with } \quad \alpha  = \lim_{n\rightarrow \infty} \frac{m}{n}, 
  \label{eq:ex0a16}
\end{equation}
where $\delta_u$ is a (small) predetermined pattern vicinity. In more practical terms, $\alpha_c(t)$ is the maximal number of patterns for which the dynamics in (\ref{eq:ex0a0}) has a local minimum within $\delta_u$. To facilitate exposition, we utilize statistical universality and for the rest of analysis take $\tilde{G}$ as comprised of $\sqrt{n}$ scaled independent standard normals.

\subsection{Free energy capacity representation}
 \label{sec:feeeng}

As implied by (\ref{eq:ex0a16})), understanding $\xi_1(\delta)$ is of critical importance for finding $\alpha_c(t)$. Following into the footsteps of
\cite{StojnicGardGen13,Stojnichophebnoise26}, we focus on (\ref{eq:ex0a9a6}) and show that it directly relates to studying \emph{free energies} in statistical physics.  

We set
\begin{equation}
f(\tilde{\nu}_x,\tilde{\y};\nu,\y_1,\z)
  =  
  2\y_1 (1-2\delta)
- \frac{1}{ n}\left \| 2\z + \nu \bar{\g}^{(1)} \right \|_1
 + \y_1^2 +  \|\tilde{\y}\|_2^2 +  \frac{t}{n}\| \y_1\bar{\g}^{(1)} +\z \|_2^2 
- \nu (1-2\delta) 
 -\tilde{\nu}^T_x \z  , 
\label{eq:ham1a0}
\end{equation}
and define Hamiltonian 
\begin{equation}
\cH_{sq}(\tilde{G})= \tilde{\nu}_x^T\tilde{G}\tilde{\y},\label{eq:ham1}
\end{equation}
and associated partition function
\begin{equation}
Z_{sq}(\beta,\tilde{G})=\sum_{\tilde{\y},\y_1,\z} \lp \sum_{\tilde{\nu}_x,\nu}e^{\beta\lp \cH_{sq}(\tilde{G}) +f(\tilde{\nu}_x,\tilde{\y};\nu,\y_1,\z) \rp } \rp^{-1}.  \label{eq:partfun}
\end{equation}
The average free energy in the thermodynamic limit is then given as
\begin{eqnarray}
f_{sq}(\beta) & = & \lim_{n\rightarrow\infty}\frac{\mE_{\tilde{G}}\log{(Z_{sq}(\beta,\tilde{G})})}{\beta  }
=\lim_{n\rightarrow\infty} \frac{\mE_{\tilde{G}}\log\lp
\sum_{\tilde{\y},\y_1,\z} \lp \sum_{\tilde{\nu}_x,\nu}e^{\beta\lp \cH_{sq}(\tilde{G}) +f(\tilde{\nu}_x,\tilde{\y};\nu,\y_1,\z) \rp } \rp^{-1}
\rp}{\beta  } \nonumber \\
& = &\lim_{n\rightarrow\infty} \frac{\mE_{\tilde{G}}\log\lp 
\sum_{\tilde{\y},\y_1,\z} \lp \sum_{\tilde{\nu}_x,\nu}e^{\beta\lp 
\tilde{\nu}_x^T\tilde{G}\tilde{\y}
 +f(\tilde{\nu}_x,\tilde{\y};\nu,\y_1,\z) \rp } \rp^{-1}
\rp}{\beta  }.\label{eq:logpartfunsqrt}
\end{eqnarray}
As a notational convention, subscripts next to $\mP$ and $\mE$ denote the underlying randomness (when clear from the context, the randomness is left unspecified).

In the ground state regime    
\begin{eqnarray}
f_{sq}(\infty)  & \triangleq  &  \lim_{\beta\rightarrow\infty}f_{sq}(\beta)  = 
\lim_{\beta,n\rightarrow\infty}\frac{\mE_{\tilde{G}}\log{(Z_{sq}(\beta,\tilde{G})})}{\beta  }
\nonumber \\
& = &
 \lim_{n\rightarrow\infty} 
 \mE_{\tilde{G}} \max_{\tilde{\y},\y_1,\z}  - \max_{\tilde{\nu}_x,\nu} \lp\tilde{\nu}_x^T\tilde{G}\tilde{\y} +   f(\tilde{\nu}_x,\tilde{\y};\nu,\y_1,\z)  \rp  
 \nonumber \\
& = &
- \lim_{n\rightarrow\infty} \mE_{\tilde{G}} \min_{\tilde{\y},\y_1,\z}   \max_{\tilde{\nu}_x,\nu} \lp \tilde{\nu}_x^T\tilde{G}\tilde{\y} +
f(\tilde{\nu}_x,\tilde{\y};\nu,\y_1,\z)  \rp  .
  \label{eq:limlogpartfunsqrta0}
\end{eqnarray}
It is then not that hard to see that (\ref{eq:limlogpartfunsqrta0}) is directly related to (\ref{eq:ex0a9a5})--(\ref{eq:ex0a16}) and  consequently to   $\alpha_c(t)$. However, one should keep in mind that finding $f_{sq}(\infty)$ directly is usually not easy. Instead, one first studies  $f_{sq}(\beta)$ for a general $\beta$ and then determines the $\beta\rightarrow\infty$ limit. Since such a limiting specialization is eventually awaiting, we on occasion neglect details insignificant for the $\beta\rightarrow\infty$ regime.

\section{Connecting dreaming Hopfield dynamics capacity and RDT}
\label{sec:randlincons}

Since the free energy in (\ref{eq:logpartfunsqrt}) directly relates to \emph{bilinearly indexed} (bli) random process $\tilde{\nu}_x^T\tilde{G}\tilde{\y}$, one can make use of the bli results obtained in \cite{Stojnicsflgscompyx23,Stojnicnflgscompyx23,Stojnicflrdt23}. To that end, we follow the mechanisms presented in \cite{Stojnicalgbp25,Stojnicalgsbp26,Stojnichophebnoise26}. 

We consider two spherical sets $\cX\subseteq \nu_x \mS^n$ and $\cY\subseteq y \mS^{m-1}$ (with $\mS^p$ being the unit sphere in $\mR^p$) and function $f_S(\cdot):\mR^{n+m-1}\rightarrow R$. For $r\in\mN$, let  $\p=[\p_0,\p_1,\dots,\p_{r+1}]$, $\q=[\q_0,\q_1,\dots,\q_{r+1}]$, and $\c=[\c_0,\c_1,\dots,\c_{r+1}]$ be such that
 \begin{eqnarray}\label{eq:hmsfl2}
1=\p_0\geq \p_1\geq \p_2\geq \dots \geq \p_r\geq \p_{r+1} & = & 0 \nonumber \\
1=\q_0\geq \q_1\geq \q_2\geq \dots \geq \q_r\geq \q_{r+1} & = &  0,
 \end{eqnarray}
$\c_0=1$, $\c_{r+1}=0$. For any $k\in\{1,2,\dots,r+1\}$, we take ${\mathcal U}_k\triangleq [u^{(4,k)},\u^{(2,k)},\h^{(k)}]$ where the elements of  $u^{(4,k)}\in\mR$, $\u^{(2,k)}\in\mR^{m}$, and $\h^{(k)}\in\mR^n$ are independent standard normals. Let
  \begin{eqnarray}\label{eq:fl4}
\bar{\psi}_{S,\infty}(f_{S},\cX,\cY,\p,\q,\c,s)  =
 \mE_{G,{\mathcal U}_{r+1}} \frac{1}{n\c_r} \log
\lp \mE_{{\mathcal U}_{r}} \lp \dots \lp \mE_{{\mathcal U}_3}\lp\lp\mE_{{\mathcal U}_2} \lp \lp Z_{S,\infty}\rp^{\c_2}\rp\rp^{\frac{\c_3}{\c_2}}\rp\rp^{\frac{\c_4}{\c_3}} \dots \rp^{\frac{\c_{r}}{\c_{r-1}}}\rp, \nonumber \\
 \end{eqnarray}
with
\begin{eqnarray}\label{eq:fl5}
Z_{S,\infty} & \triangleq & e^{D_{0,S,\infty}} \nonumber \\
 D_{0,S,\infty} & \triangleq  &  \max_{\tilde{\nu}_x\in\cX } s \max_{\tilde{\y}\in\cY }
 \lp   n f_{S}
+   n y    \lp\sum_{k=2}^{r+1}c_k\h^{(k)}\rp^T\tilde{\nu}_x
+   \sqrt{n}  \nu_x \tilde{\y}^T\lp\sum_{k=2}^{r+1}b_k\u^{(2,k)}\rp \rp \nonumber  \\
 b_k & \triangleq & b_k(\p,\q)=\sqrt{\p_{k-1}-\p_k} \nonumber \\
c_k & \triangleq & c_k(\p,\q)=\sqrt{\q_{k-1}-\q_k},
 \end{eqnarray}
and $s^2=1$. We first observe that $\bar{\psi}_{S,\infty}(f_{S},\cX,\cY,\p,\q,\c,s) $  in (\ref{eq:fl4}) is practically relevant only for $r\geq 2$. To ensure notational smoothness, we then say that the extension to $r=1$ is obtained from (\ref{eq:fl4})  for $r=2$ under the $\lim_{\p_2,\q_2,c_2\rightarrow 0}$. Equipped with all of the above definitions, we are in position to recall the following fundamental fl-RDT theorem.

\begin{theorem} \cite{Stojnicflrdt23,Stojnicalgbp25,Stojnicalgsbp26}
\label{thm:thmsflrdt1}  Assume the so-called linear regime where  $\alpha=\lim_{n\rightarrow\infty} \frac{m}{n}$ remain constant as  $m$ and $n$ grow. Let $\tilde{G}\in\mR^{m-1 \times n}$ be comprised of independent standard normals. For scalars $\nu_x,y>0$ let $\cX\subseteq \frac{\nu_x}{\sqrt{n}}\mS^n$ and $\cY\subseteq y\mS^{m-1}$ be spherical subsets.  Assume that  (\ref{eq:hmsfl2})--({\ref{eq:fl5}}) hold for an $r\in \mN$ (possibly $r\rightarrow \infty$). Consider the complete stationarized fl-RDT frame from \cite{Stojnicflrdt23,Stojnicalgbp25,Stojnicalgsbp26} and for a given function $f_S(\cdot):R^{m+n-1}\rightarrow R$ set
\begin{align}\label{eq:thmsflrdt2eq1a0}
   \psi_{rp} & \triangleq - \max_{\tilde{\nu}_x\in\cX} s \max_{\tilde{\y}\in\cY} \lp \tilde{\nu}_x^T\tilde{G}\tilde{\y} + f_S(\cdot) \rp
   \qquad  \mbox{(\bl{\textbf{random primal}})} \nonumber \\
   \psi_{rd}(\p,\q,\c) & \triangleq    \frac{\nu_x^2y^2}{2}    \sum_{k=2}^{r+1}\Bigg(\Bigg.
   \p_{k-1}\q_{k-1}
   -\p_{k}\q_{k}
  \Bigg.\Bigg)
\c_k
  - \bar{\psi}_{S,\infty}(f_S(\cdot ),\cX,\cY,\p,\q,\c,s) \quad \mbox{(\bl{\textbf{fl random dual}})}. \nonumber \\
 \end{align}
Let $\hat{\p_0}\rightarrow 1$, $\hat{\q_0}\rightarrow 1$, and $\hat{\c_0}\rightarrow 1$, $\hat{\p}_{r+1}=\hat{\q}_{r+1}=\hat{\c}_{r+1}=0$ and  let the non-fixed parts of $\hat{\p}$, $\hat{\q}$, and  $\hat{\c}$ be the solutions of the following system
\begin{eqnarray}\label{eq:thmsflrdt2eq2a0}
   \frac{d \psi_{rd}(\p,\q,\c)}{d\p} =  0,\quad
   \frac{d \psi_{rd}(\p,\q,\c)}{d\q} =  0,\quad
   \frac{d \psi_{rd}(\p,\q,\c)}{d\c} =  0.
 \end{eqnarray}
 Then,
\begin{eqnarray}\label{eq:thmsflrdt2eq3a0}
    \lim_{n\rightarrow\infty}  \mE_{\tilde{G}}  \psi_{rp} 
  & = &
 \lim_{n,r\rightarrow\infty} \psi_{rd}(\hat{\p},\hat{\q},\hat{\c}) \qquad \mbox{(\bl{\textbf{strong sfl random duality}})},\nonumber \\
 \end{eqnarray}
where $\bar{\psi}_{S,\infty}(\cdot)$ is as in (\ref{eq:fl4})-(\ref{eq:fl5}).
 \end{theorem}

Familiarity with replica theory and  Parisi's RSB ansatz in particular \cite{Parisi80,Par79,Par80,Par83}, allows to observe presence of nesting averaging of added Gaussian sequences in the above theorem. While system replication (critically needed to create  \emph{index decoupling} within replica methods)  is absent in (\ref{eq:hmsfl2})--({\ref{eq:thmsflrdt2eq3a0}), the presence of bilinearly coupled $f_{sq}(\cdot)$ and fully decoupled $\bar{\psi}_{S,\infty}(\cdot)$ provides a bit of resembling decoupling flair. However, the underlying mathematical machinery leans on studies of nested random processes and is completely unrelated to any form of replication (more on the core RDT concepts and associated algorithmic and machine learning intricacies can be found in \cite{Stojnicsgenprovrsb23,Stojnicnflgscompyx23,StojnicRegRndDlt10,StojnicGardGen13,Stojnicalgbp25,Stojnicclupsk25,Stojnicalgsbp26,StojnicNN27,Stojnictcmspnncaprdt23,Stojnictcmspnncapliftedrdt23}).

Simplified structure of the \emph{random dual} is the key benefit offered by Theorem \ref{thm:thmsflrdt1}. Whether such a benefit is of any practical relevance ultimately relies on one's ability to conduct underlying numerical evaluations. Two types of obstacles are typically faced in this regard: (\textbf{\emph{i}}) Lack of component-wise structures in sets $\cX$ and $\cY$  may make decoupling of $\tilde{\nu}_x$ and/or $\tilde{\y}$ as not overly trivial; and  (\textbf{\emph{ii}}) Since \emph{a priori} arbitrarily large values of  $r$   are allowed, the associated $r$ convergence may not be sufficiently fast to make numerical evaluations on higher lifting levels feasible. Keeping in mind related Hopfield-Hebbian dynamics considerations from \cite{Stojnichebhop24,Stojnichophebnoise26}, the impact of the latter is likely irrelevant. However, the former may pose a serious challenge and we discuss it below in detail.

\subsection{Specializations}
\label{sec:spec}

In the following corollaries we introduce a couple of specializations that make generic results of Theorem \ref{thm:thmsflrdt1}  practically operational.

\begin{corollary}
\label{cor:corsflrdt1}  Assume the setup of Theorem \ref{thm:thmsflrdt1}. For scalars $\y_1>0$ and $\nu$ and vector $\z\in\mR^n$  let  $f(\tilde{\nu}_x,\tilde{\y};\nu,\y_1,\z)$ be as in (\ref{eq:ham1a0}).
Let $\hat{\p_0}\rightarrow 1$, $\hat{\q_0}\rightarrow 1$, and $\hat{\c_0}\rightarrow 1$, $\hat{\p}_{r+1}=\hat{\q}_{r+1}=\hat{\c}_{r+1}=0$ and  let the non-fixed parts of $\hat{\p}$, $\hat{\q}$, and  $\hat{\c}$ be the solutions of the following system
\begin{eqnarray}\label{eq:corthmsflrdt2eq2a0}
   \frac{d \psi_{rd}(\p,\q,\c)}{d\p} =  0,\quad
   \frac{d \psi_{rd}(\p,\q,\c)}{d\q} =  0,\quad
   \frac{d \psi_{rd}(\p,\q,\c)}{d\c} =  0.
 \end{eqnarray}
 Then,
\begin{eqnarray}\label{eq:corthmsflrdt2eq3a0}
    \lim_{n\rightarrow\infty}  \mE_G  \psi_{rp} 
  & = &
 \lim_{n,r\rightarrow\infty} \psi_{rd}(\hat{\p},\hat{\q},\hat{\c}) \qquad \mbox{(\bl{\textbf{strong sfl random duality}})},
 \end{eqnarray}
where $\bar{\psi}_{S,\infty}(\cdot)$ is as in (\ref{eq:fl4})-(\ref{eq:fl5}) and
\begin{equation}\label{eq:corfl5}
  D_{0,S,\infty}  =   \max_{\tilde{\y}\in\cY  ,\y_1>0 , \z\in\mR^{n}} s \max_{\tilde{\nu}_x\in\cX,\nu}
 \lp   n f(\tilde{\nu}_x,\tilde{\y};\nu,\y_1,\z)
+    n y  \lp\sum_{k=2}^{r+1}c_k\h^{(k)}\rp^T\tilde{\nu}_x
+   \sqrt{n}  \nu_x \tilde{\y}^T\lp\sum_{k=2}^{r+1}b_k\u^{(2,k)}\rp \rp  .
 \end{equation}
 \end{corollary}
\begin{proof}
Follows immediately from Theorem \ref{thm:thmsflrdt1} after choosing $f_S(\cdot)$ as $f(\tilde{\nu}_x,\tilde{\y};\nu,\y_1,\z)$ from (\ref{eq:ham1a0}) and trivially adjusting for additional optimizations and scalings.
 \end{proof}

We also complement the above functional specialization with decoupling
$\cX$ and $\cY$ specializations. For eventual concrete implementations, we find it useful to split these specializations into two separate parts presented below in Corollaries \ref{cor:corsflrdt2} and \ref{cor:corsflrdt3}.

To that end, we first set
  \begin{eqnarray}\label{eq:prac2}
\varphi(D,\c) & = &
 \mE_{G,{\mathcal U}_{r+1}} \frac{1}{\c_r} \log
\lp \mE_{{\mathcal U}_{r}} \lp \dots \lp \mE_{{\mathcal U}_3}\lp\lp\mE_{{\mathcal U}_2} \lp
\lp    e^{D}   \rp^{\c_2}\rp\rp^{\frac{\c_3}{\c_2}}\rp\rp^{\frac{\c_4}{\c_3}} \dots \rp^{\frac{\c_{r}}{\c_{r-1}}}\rp. 
  \end{eqnarray}
After defining
\begin{eqnarray}\label{eq:prac4}
f_1(\nu,\y_1,y)
 & =  &
  2\y_1 (1-2\delta)
  + \y_1^2 +  y^2  
- \nu (1-2\delta) 
\nonumber \\
f_2(\nu,y,\z)
 & =  &
 -  \left \| 2\z + \nu \bar{\g}^{(1)}  \right \|_1
 +  t\| \y_1\bar{\g}^{(1)} +\z \|_2^2 
 \nonumber \\
   D^{(tot,1)} & =  &  
     -  \min_{\z\in\mR^n} 
\Bigg (\Bigg .  f_2(\nu,y,\z)
+ \sqrt{n} \nu_x \Bigg (\Bigg .
 - y\left \| \sum_{k=2}^{r+1}b_k\u^{(2,k)} \right \|_2  
+   \left \| y\sum_{k=2}^{r+1}c_k\h^{(k)}  - \z \right \|_2  
  \Bigg . \Bigg )
\Bigg . \Bigg ),  
 \end{eqnarray}
 and
\begin{eqnarray}
    \bar{\psi}_{rd,1}
  \triangleq    \bar{\psi}_{rd,1}(\p,\q,\c,y,\y_1,\nu_x,\nu) 
  \triangleq
    \frac{\nu_x^2y^2}{2}    \sum_{k=2}^{r+1}\Bigg(\Bigg.
    \p_{k-1} \q_{k-1}
   -\p_{k} \q_{k}
  \Bigg.\Bigg)
\hat{\c}_k
  - \frac{1}{n}\varphi(D^{(tot,1)},\c)  + f_1(\nu,\y_1,y)
,
  \label{eq:negprac13}
\end{eqnarray}
 the following corollary can be formulated.

\begin{corollary}
\label{cor:corsflrdt2} 
  Assume the setup of Corollary \ref{cor:corsflrdt1} with $s=-1$. For $\varphi(\cdot)$ as in (\ref{eq:prac2}) and $\bar{\psi}_{rd,1}(\cdot)$ as in (\ref{eq:negprac13}), let the ``fixed'' parts of $\hat{\p}$, $\hat{\q}$, and $\hat{\c}$ satisfy $\hat{\p}_1\rightarrow 1$, $\hat{\q}_1\rightarrow 1$, $\hat{\c}_1\rightarrow 1$, $\hat{\p}_{r+1}=\hat{\q}_{r+1}=\hat{\c}_{r+1}=0$ and let the ``non-fixed'' parts of $\hat{\p}_k$, $\hat{\q}_k$, and $\hat{\c}_k$ ($k\in\{2,3,\dots,r\}$) satisfy
  \begin{eqnarray}\label{eq:negthmprac1eq1}
   \frac{d \bar{\psi}_{rd,1} }{d\p} =
   \frac{d \bar{\psi}_{rd,1} }{d\q} =
   \frac{d \bar{\psi}_{rd,1} }{d\c} = 
   \frac{d \bar{\psi}_{rd,1} }{d y} = 
   \frac{d \bar{\psi}_{rd,1} }{d\y_1}  = 
   \frac{d \bar{\psi}_{rd,1} }{d \nu_x} = 
   \frac{d \bar{\psi}_{rd,1} }{d\nu}  = 0.
    \end{eqnarray}
One then has
 \begin{align}
 \lim_{n\rightarrow\infty} \psi_{rd}(\hat{\p},\hat{\q},\hat{\c})
     & =  \lim_{n\rightarrow \infty}   \min_{y,\y_1>0} \max_{\nu_x>0,\nu} 
     \lp
     \frac{\nu_x^2y^2}{2}    \sum_{k=2}^{r+1}\Bigg(\Bigg.
   \hat{\p}_{k-1}\hat{\q}_{k-1}
   -\hat{\p}_{k}\hat{\q}_{k}
  \Bigg.\Bigg)
\hat{\c}_k
  - \frac{1}{n}\varphi(D^{(tot,1)},\c)  + f_1(\nu,\y_1,y) \rp
\nonumber \\
& =   \lim_{n\rightarrow\infty}  \min_{y,\y_1>0} \max_{\nu_x>0,\nu} \bar{\psi}_{rd,1}(\hat{\p},\hat{\q},\hat{\c},y,\y_1,\nu_x,\nu) , 
   \label{eq:negthmprac1eq2}
\end{align}
with $c_k(\hat{\p},\hat{\q})   =  \sqrt{\hat{\q}_{k-1}-\hat{\q}_k}$ and $b_k(\hat{\p},\hat{\q})   =  \sqrt{\hat{\p}_{k-1}-\hat{\p}_k}$.
\end{corollary}
\begin{proof}
Follows from Corollary \ref{cor:corsflrdt1} after splitting $f(\tilde{\nu}_x,\tilde{\y};\nu,\y_1,\z)$ into $\z$-independent ($f_1(\nu,\y_1,y) $) and $\z$-dependent ($f_2(\nu,y,\z)$) parts.
\end{proof}

We now additionally define
 \begin{eqnarray}\label{eq:l2prac4}
 f_{2,i}(\nu,y,\z)
 & =  &
 -  \left | 2\z_i + \nu \bar{\g}_i^{(1)}  \right |
 +  t\lp \y_i\bar{\g}_i^{(1)} +\z_i\rp^2 
 \nonumber \\
   D_i^{(+)} & =  &  
       \min_{\z\in\mR^n} 
\Bigg (\Bigg .  f_{2,i}(\nu,y,\z)
+ \nu_x    \frac{\lp y\sum_{k=2}^{r+1}c_k\h_i^{(k)}  - \z_i \rp^2}{4\gamma_1}  
 \Bigg . \Bigg )
 \nonumber \\
   D_i^{(-)} & =  &  
 \nu_x  y\frac{ \lp \sum_{k=2}^{r+1}b_k\u_i^{(2,k)} \rp^2 }{4\gamma_{sq}}  
  ,  
   \end{eqnarray}
 and
\begin{eqnarray}
   \bar{\psi}_{rd}
 &\triangleq  &   \bar{\psi}_{rd}(\p,\q,\c,\gamma_{sq},\gamma_1,y,\y_1,\nu_x,\nu) 
  \nonumber \\
  & \triangleq &
  \frac{\nu_x^2y^2}{2}    \sum_{k=2}^{r+1}\Bigg(\Bigg.
    \p_{k-1} \q_{k-1}
   -\p_{k} \q_{k}
  \Bigg.\Bigg)
\hat{\c}_k
  - \varphi(-D_1^{(+)},\c)   - \alpha \varphi(D_1^{(-)},\c)  - f_1(\nu,\y_1,y) -\nu_x y \gamma_{sq} +\nu_x\gamma_1 .\nonumber \\
  \label{eq:l2negprac13}
\end{eqnarray}

\begin{corollary}
\label{cor:corsflrdt3} 
  Assume the setup of Corollary \ref{cor:corsflrdt1} with $s=-1$. For $\varphi(\cdot)$ as in (\ref{eq:prac2}) and $\bar{\psi}_{rd}(\cdot)$ as in (\ref{eq:l2negprac13}), let the ``fixed'' parts of $\hat{\p}$, $\hat{\q}$, and $\hat{\c}$ satisfy $\hat{\p}_1\rightarrow 1$, $\hat{\q}_1\rightarrow 1$, $\hat{\c}_1\rightarrow 1$, $\hat{\p}_{r+1}=\hat{\q}_{r+1}=\hat{\c}_{r+1}=0$ and let the ``non-fixed'' parts of $\hat{\p}_k$, $\hat{\q}_k$, and $\hat{\c}_k$ ($k\in\{2,3,\dots,r\}$) satisfy
  \begin{eqnarray}\label{eq:l2negthmprac1eq1}
   \frac{d \bar{\psi}_{rd} }{d\p} =
   \frac{d \bar{\psi}_{rd} }{d\q} =
   \frac{d \bar{\psi}_{rd} }{d\c}  =
   \frac{d \bar{\psi}_{rd} }{d \gamma_{sq}} = 
   \frac{d \bar{\psi}_{rd} }{d \gamma_1}  = 
   \frac{d \bar{\psi}_{rd} }{d y} = 
   \frac{d \bar{\psi}_{rd} }{d\y_1}  = 
   \frac{d \bar{\psi}_{rd} }{d \nu_x} = 
   \frac{d \bar{\psi}_{rd} }{d\nu}  =  0.
    \end{eqnarray}
One then has
 \begin{eqnarray}
 \lim_{n\rightarrow\infty} \psi_{rd}(\hat{\p},\hat{\q},\hat{\c})
 & = &    \min_{\gamma_1,y,\y_1>0} \max_{\gamma_{sq},\nu_x>0,\nu} \bar{\psi}_{rd}(\hat{\p},\hat{\q},\hat{\c},\gamma_{sq},\gamma_1,y,\y_1,\nu_x,\nu) , 
   \label{eq:l2negthmprac1eq2}
\end{eqnarray}
with $c_k(\hat{\p},\hat{\q})   =  \sqrt{\hat{\q}_{k-1}-\hat{\q}_k}$ and $b_k(\hat{\p},\hat{\q})   =  \sqrt{\hat{\p}_{k-1}-\hat{\p}_k}$.
\end{corollary}
\begin{proof}
One first observes 
\begin{eqnarray}
   \label{eq:l2cor3pr1}
f_2(\nu,y,\z)
 & =  &
 -  \left \| 2\z + \nu \bar{\g}^{(1)}  \right \|_1
 +  t\| \y_1\bar{\g}^{(1)} +\z \|_2^2 
\nonumber \\
& = &
\sum_{i=1}^{n} \lp -  \left | 2\z_i + \nu \bar{\g}_i^{(1)}  \right |
 +  t\lp \y_i\bar{\g}_i^{(1)} +\z_i\rp^2 \rp 
\nonumber \\
& = &
 \sum_{i=1}^{n}  f_{2,i}(\nu,y,\z) .
\end{eqnarray}
Utilization of the square root trick then gives
\begin{align}
   \label{eq:l2cor3pr2}
    D^{(tot)} & =     D^{(tot,1)}
    \nonumber \\
    &  \quad
     -  \min_{\z\in\mR^n,\gamma_1} \max_{\gamma_{sq}} 
\Bigg (\Bigg .  f_2(\nu,y,\z)
+ \sqrt{n} \nu_x \Bigg (\Bigg .
 - y  \frac{ \left \| \sum_{k=2}^{r+1}b_k\u^{(2,k)} \right \|_2^2}{4\gamma_{sq}} -y\gamma_{sq}  
+  \frac{ \left \| y\sum_{k=2}^{r+1}c_k\h^{(k)}  - \z \right \|_2^2}{4\gamma_1}  
+ \gamma_1
  \Bigg . \Bigg )
\Bigg . \Bigg ).  
 \end{align}
Introducing scaling $\gamma_{sq}\rightarrow \gamma_{sq}\sqrt{n}$ and  $\gamma_{1}\rightarrow \gamma_{1}\sqrt{n}$, we further find
\begin{align}
   \label{eq:l2cor3pr3}
    D^{(tot)} 
    & =    
     -  \min_{\gamma_1} \max_{\gamma_{sq}} 
    \lp \sum_{i=1}^{n} D_i^{(+)} - \sum_{i=1}^{m} D_i^{(-)}  
-ny\nu_x\gamma_{sq} +n\nu_x\gamma_1   \rp 
\nonumber \\
    & =    
       \max_{\gamma_1} \min_{\gamma_{sq}} 
    \lp  -\sum_{i=1}^{n} D_i^{(+)} + \sum_{i=1}^{m} D_i^{(-)}  
+ ny\nu_x\gamma_{sq} - n\nu_x\gamma_1   \rp  ,  
 \end{align}
where $D_i^{(+)} $ and $D_i^{(-)} $ are as in (\ref{eq:l2prac4}). Also,
\begin{align}
   \label{eq:l2cor3pr4}
-\frac{1}{n}\varphi(D^{(tot,1)},\c) 
 & =
-\frac{1}{n}\varphi(D^{(tot)},\c) 
\nonumber \\
& =
-\frac{1}{n}\varphi \lp    
   \max_{\gamma_1} \min_{\gamma_{sq}} 
      -\sum_{i=1}^{n} D_i^{(+)} + \sum_{i=1}^{m} D_i^{(-)}  
+ ny\nu_x\gamma_{sq} - n\nu_x\gamma_1     ,\c\rp 
\nonumber \\
& =
-   \max_{\gamma_1} \min_{\gamma_{sq}} 
\frac{1}{n}\varphi \lp    
      -\sum_{i=1}^{n} D_i^{(+)} + \sum_{i=1}^{m} D_i^{(-)}  
+ ny\nu_x\gamma_{sq} - n\nu_x\gamma_1     ,\c\rp 
\nonumber \\
& =
  \min_{\gamma_1} \max_{\gamma_{sq}} 
- \frac{1}{n}\varphi \lp    
      -\sum_{i=1}^{n} D_i^{(+)} + \sum_{i=1}^{m} D_i^{(-)}  
+ ny\nu_x\gamma_{sq} - n\nu_x\gamma_1     ,\c\rp 
\nonumber \\
& =
  \min_{\gamma_1} \max_{\gamma_{sq}} 
\lp
- \varphi \lp    
      -  D_i^{(+)} ,\c\rp  - \alpha \varphi \lp D_i^{(-)},\c\rp  
- y\nu_x\gamma_{sq} + \nu_x\gamma_1 \rp .  
\end{align}
From (\ref{eq:negthmprac1eq2}), one then obtains
 \begin{align}
 \lim_{n\rightarrow\infty} \psi_{rd}(\hat{\p},\hat{\q},\hat{\c})
   &   =  \lim_{n\rightarrow \infty}   \min_{y,\y_1>0} \max_{\nu_x>0,\nu} 
     \lp
     \frac{\nu_x^2y^2}{2}    \sum_{k=2}^{r+1}\Bigg(\Bigg.
   \hat{\p}_{k-1}\hat{\q}_{k-1}
   -\hat{\p}_{k}\hat{\q}_{k}
  \Bigg.\Bigg)
\hat{\c}_k
  - \frac{1}{n}\varphi(D^{(tot,1)},\c)  + f_1(\nu,\y_1,y) \rp
\nonumber \\
     & =     \min_{\gamma_1,y,\y_1>0} \max_{\gamma_{sq},\nu_x>0,\nu} 
     \Bigg(\Bigg.
     \frac{\nu_x^2y^2}{2}    \sum_{k=2}^{r+1}\Bigg(\Bigg.
   \hat{\p}_{k-1}\hat{\q}_{k-1}
   -\hat{\p}_{k}\hat{\q}_{k}
  \Bigg.\Bigg)
\hat{\c}_k
 \nonumber \\
&\quad  - \varphi \lp    
      -  D_i^{(+)} ,\c\rp  - \alpha \varphi \lp D_i^{(-)},\c\rp  
- y\nu_x\gamma_{sq} + \nu_x\gamma_1 + f_1(\nu,\y_1,y)   \Bigg.\Bigg)
\nonumber \\
& =     \min_{\gamma_1,y,\y_1>0} \max_{\gamma_{sq}\nu_x>0,\nu} \bar{\psi}_{rd}(\hat{\p},\hat{\q},\hat{\c},\gamma_{sq},\gamma_1,y,\y_1,\nu_x,\nu) , 
   \label{eq:l2cor3pr5}
\end{align}
which matches (\ref{eq:l2negthmprac1eq2}) and completes the proof.
\end{proof}

\section{First level of lifting}
\label{sec:firstlev}

We first consider practical analytical implementation of the above machinery and then discuss the concrete numerical results that it produces.

\subsection{Analytical implementation}
\label{sec:pracimp}

For the first lifting level, we rely on Corollary \ref{cor:corsflrdt2} and take $r=1$ with $\hat{\p}_1\rightarrow 1$ and $\hat{\q}_1\rightarrow 1$ which, together with $\hat{\p}_{r+1}=\hat{\p}_{2}=\hat{\q}_{r+1}=\hat{\q}_{2}=0$, and $\hat{\c}_{2}\rightarrow 0$, first gives
\begin{eqnarray}\label{eq:negprac19b0}
f_1(\nu,\y_1,y)
 & =  &
  2\y_1 (1-2\delta)
  + \y_1^2 +  y^2  
- \nu (1-2\delta) 
\nonumber \\
f_2(\nu,y,\z)
 & =  &
 -  \left \| 2\z + \nu \bar{\g}^{(1)}  \right \|_1
 +  t\| \y_1\bar{\g}^{(1)} +\z \|_2^2 
 \nonumber \\
   D^{(tot,1)} & =  &  
     -  \min_{\z\in\mR^n} 
\Bigg (\Bigg .  f_2(\nu,y,\z)
+ \sqrt{n} \nu_x \Bigg (\Bigg .
 - y\left \| \sum_{k=2}^{r+1}b_k\u^{(2,k)} \right \|_2  
+   \left \| y\sum_{k=2}^{r+1}c_k\h^{(k)}  - \z \right \|_2  
  \Bigg . \Bigg )
\Bigg . \Bigg ),  
 \end{eqnarray}
and then
\begin{align}\label{eq:negprac19}
    \bar{\psi}_{rd,1}^{(1)} 
    & =
    \bar{\psi}_{rd,1}^{(1)}(\p,\q,\c,y,\y_1,\nu_x,\nu) 
\nonumber \\
    & =
        \frac{\nu_x^2y^2}{2}   
\hat{\c}_2
  - \frac{1}{n}\varphi(D^{(tot,1)},\c)  + f_1(\nu,\y_1,y)
\nonumber \\
& =
        \frac{\nu_x^2y^2}{2}   
\hat{\c}_2
  - \frac{1}{n}\varphi(D^{(tot,1)},\c)  + 
  2\y_1 (1-2\delta)
  + \y_1^2 +  y^2  
- \nu (1-2\delta) 
\nonumber \\
& =
        \frac{\nu_x^2y^2}{2}   
\hat{\c}_2
  - \frac{1}{n \hat{\c}_2}\log\lp \mE_{{\mathcal U}_2} e^{ \hat{\c}_2 D^{(tot,1)}}\rp
  + 
  2\y_1 (1-2\delta)
  + \y_1^2 +  y^2  
- \nu (1-2\delta) 
\nonumber \\
& \rightarrow
        \frac{\nu_x^2y^2}{2}   
\hat{\c}_2
  - \frac{1}{n \hat{\c}_2}\log\lp 1 + \mE_{{\mathcal U}_2} \hat{\c}_2 D^{(tot,1)}  \rp
  + 
  2\y_1 (1-2\delta)
  + \y_1^2 +  y^2  
- \nu (1-2\delta)  
\nonumber \\
& \rightarrow
   -  \frac{\mE_{{\mathcal U}_2}  D^{(tot,1)} }{n } 
  + 
  2\y_1 (1-2\delta)
  + \y_1^2 +  y^2  
- \nu (1-2\delta)  
\nonumber \\
& \rightarrow
     \frac{1}{n } 
\mE_{{\mathcal U}_2}    \min_{\z\in\mR^n} 
\Bigg (\Bigg .  f_2(\nu,y,\z)
+ \sqrt{n} \nu_x \Bigg (\Bigg .
 - y\left \| \u^{(2,2)} \right \|_2  
+   \left \| y \h^{(2)}  - \z \right \|_2  
  \Bigg . \Bigg )
\Bigg . \Bigg ) 
\nonumber \\
&\quad   + 
  2\y_1 (1-2\delta)
  + \y_1^2 +  y^2  
- \nu (1-2\delta) . 
   \end{align}
  One then also has
\begin{align}\label{eq:negprac19a1}
\lim_{n\rightarrow\infty}  \min_{y,\y_1>0} \max_{\nu_x>0,\nu}
    \bar{\psi}_{rd,1}^{(1)} 
    & =
\lim_{n\rightarrow\infty}  \min_{y,\y_1>0} \max_{\nu_x>0,\nu}
    \bar{\psi}_{rd,1}^{(1)}(\p,\q,\c,y,\y_1,\nu_x,\nu) 
 \nonumber \\
& \rightarrow
\lim_{n\rightarrow\infty}  \min_{y,\y_1>0} \max_{\nu_x>0,\nu}
\mE_{{\mathcal U}_2}    \min_{\z\in\mR^n} 
\Bigg (\Bigg .  \frac{ f_2(\nu,y,\z)
}{n } 
+ \frac{\nu_x}{\sqrt{n}} \Bigg (\Bigg .
 - y\left \| \u^{(2,2)} \right \|_2  
+   \left \| y \h^{(2)}  - \z \right \|_2  
  \Bigg . \Bigg )
\Bigg . \Bigg ) 
\nonumber \\
&\quad   + 
  2\y_1 (1-2\delta)
  + \y_1^2 +  y^2  
- \nu (1-2\delta) . 
   \end{align}
Relying on concentrations and recognizing Lagrangian role of $\nu_x$ the above can be written in an analogous way as
\begin{align}\label{eq:negprac19a2}
\lim_{n\rightarrow\infty}  \min_{y,\y_1>0} \max_{\nu_x>0,\nu}
    \bar{\psi}_{rd,1}^{(1)} 
  & \rightarrow
\lim_{n\rightarrow\infty}  \min_{y,\y_1>0} \max_{\nu_x>0,\nu}
\mE_{{\mathcal U}_2}    \min_{\z\in\mR^n} 
\Bigg (\Bigg .  \frac{ f_2(\nu,y,\z)
}{n } 
+ \frac{\nu_x}{n} \Bigg (\Bigg .
 - y^2\left \| \u^{(2,2)} \right \|_2^2  
+   \left \| y \h^{(2)}  - \z \right \|_2^2  
  \Bigg . \Bigg )
\Bigg . \Bigg ) 
\nonumber \\
&\quad   + 
  2\y_1 (1-2\delta)
  + \y_1^2 +  y^2  
- \nu (1-2\delta) 
\nonumber \\
 & \rightarrow
\lim_{n\rightarrow\infty}  \min_{y,\y_1>0} \max_{\nu_x>0,\nu}
\mE_{{\mathcal U}_2}    \min_{\z\in\mR^n} 
\Bigg (\Bigg .  \frac{ f_2(\nu,y,\z)
}{n } 
+ \frac{\nu_x}{n} \left \| y \h^{(2)}  - \z \right \|_2^2  
\Bigg . \Bigg ) 
\nonumber \\
&\quad  
- \lim_{n\rightarrow\infty}   \frac{\nu_x y^2 }{n} \mE_{{\mathcal U}_2}  \left \| \u^{(2,2)} \right \|_2^2 
 + 
  2\y_1 (1-2\delta)
  + \y_1^2 +  y^2  
- \nu (1-2\delta) 
\nonumber \\
 & \rightarrow
\hspace{-.0in} \lim_{n\rightarrow\infty}  \min_{y,\y_1>0} \max_{\nu_x>0,\nu}
\mE_{{\mathcal U}_2}    \min_{\z\in\mR^n} 
  \frac{  -  \left \| 2\z + \nu \bar{\g}^{(1)}  \right \|_1
 +  t\| \y_1\bar{\g}^{(1)} +\z \|_2^2 
+ \nu_x \left \| y \h^{(2)}  - \z \right \|_2^2}{n } 
\nonumber \\
&\quad  
-  \alpha \nu_x y^2  
 + 
  2\y_1 (1-2\delta)
  + \y_1^2 +  y^2  
- \nu (1-2\delta) 
\nonumber \\
 & \rightarrow
\hspace{-.0in}\lim_{n\rightarrow\infty}  \min_{y,\y_1>0} \max_{\nu_x>0,\nu}
\hspace{-.035in}\mE_{{\mathcal U}_2}  \hspace{-.03in}  \min_{\z\in\mR^n} 
\Bigg (\Bigg .  \frac{  -  \left \| 2\z + \nu \bar{\g}^{(1)}  \right \|_1
 +  t\y_1^2 \|\bar{\g}^{(1)}\|_2^2  + 2t\y_1\lp\bar{\g}^{(1)}\rp^T\z + t\|\z \|_2^2 
}{n } 
\nonumber \\
& \quad + \frac{\nu_x \lp y^2 \|\h^{(2)}\|_2^2 -2y\lp\h^{(2)}\rp^T\z + \|\z \|_2^2 \rp    }{n}  
\Bigg . \Bigg ) 
\nonumber \\
& \quad  -  \alpha \nu_x y^2  
 + 
  2\y_1 (1-2\delta)
  + \y_1^2 +  y^2  
- \nu (1-2\delta) 
\nonumber \\
 & \rightarrow
\lim_{n\rightarrow\infty}  \min_{y,\y_1>0} \max_{\nu_x>0,\nu}
\mE_{{\mathcal U}_2}    \min_{\z\in\mR^n} 
\Bigg (\Bigg .  \frac{  -  \left \| 2\z + \nu \bar{\g}^{(1)}  \right \|_1
  + 2t\y_1\lp\bar{\g}^{(1)}\rp^T\z + t\|\z \|_2^2 
}{n } 
\nonumber \\
& \quad + \frac{\nu_x \lp  -2y\lp\h^{(2)}\rp^T\z + \|\z \|_2^2 \rp    }{n}  
\Bigg . \Bigg ) 
+
\mE_{{\mathcal U}_2}   \frac{t\y_1^2 \|\bar{\g}^{(1)}\|_2^2}{n}
+
\mE_{{\mathcal U}_2}   \frac{\nu_x \lp y^2 \|\h^{(2)}\|_2^2  \rp    }{n}
\nonumber \\
&
\quad  -  \alpha \nu_x y^2  
 + 
  2\y_1 (1-2\delta)
  + \y_1^2 +  y^2  
- \nu (1-2\delta) 
\nonumber \\
 & \rightarrow
  \min_{y,\y_1>0} \max_{\nu_x>0,\nu}
\mE_{{\mathcal U}_2}    \min_{\z_1\in\mR} 
\Bigg (\Bigg .   -  | 2\z_1 + \nu   |
  + 2t\y_1  \z_1 + t \z_1^2  
 +  \nu_x \lp  -2y \h_1^{(2)} \z_1 + \z_1^2 \rp     
\Bigg . \Bigg ) 
\nonumber \\
& \quad +  t\y_1^2 + \nu_x y^2  
  -  \alpha \nu_x y^2  
 + 
  2\y_1 (1-2\delta)
  + \y_1^2 +  y^2  
- \nu (1-2\delta) 
\nonumber \\
 & \rightarrow
  \min_{y,\y_1>0} \max_{\nu_x>0,\nu}
\mE_{{\mathcal U}_2}    \min_{\z_1\in\mR} 
\Bigg (\Bigg .   -  | 2\z_1 + \nu   |
  + \lp 2t\y_1    
 -  2 \nu_x y \h_1^{(2)} \rp \z_1 +  (\nu_x +t) \z_1^2      
\Bigg . \Bigg ) 
\nonumber \\
& \quad +  t\y_1^2 + \nu_x y^2  
  -  \alpha \nu_x y^2  
 + 
  2\y_1 (1-2\delta)
  + \y_1^2 +  y^2  
- \nu (1-2\delta) 
\nonumber \\
 & \rightarrow
  \min_{y,\y_1>0} \max_{\nu_x>0,\nu}
\lp f_{1,t}(y,\y_1,\nu_x,\nu) + f_{2,t}(y,\y_1,\nu_x,\nu) \rp, 
   \end{align}
 where
\begin{eqnarray}\label{eq:negprac19a3}
 f_{1,t}(y,\y_1,\nu_x,\nu) 
 & = &
 \mE_{{\mathcal U}_2}    \min_{\z_1\in\mR} 
\Bigg (\Bigg .   -  | 2\z_1 + \nu   |
  + \lp 2t\y_1    
 -  2 \nu_x y \h_1^{(2)} \rp \z_1 +  (\nu_x +t) \z_1^2      
\Bigg . \Bigg ) 
\nonumber \\
f_{2,t}(y,\y_1,\nu_x,\nu) 
 & = &
   t\y_1^2 + \nu_x y^2  
  -  \alpha \nu_x y^2  
 + 
  2\y_1 (1-2\delta)
  + \y_1^2 +  y^2  
- \nu (1-2\delta). 
  \end{eqnarray}
Set
\begin{eqnarray}\label{eq:negprac19a4}
\nu_2  =  2\y_1 t,\quad  
g_1   =  (-\nu(\nu_x+t) + \nu_2 - 2)/(2\nu_x y),\quad  
g_2  =  (-\nu(\nu_x+t) + \nu_2 + 2)/(2\nu_x y), 
 \end{eqnarray}
and
\begin{eqnarray}\label{eq:negprac19a5}
g_m   =   ( g_1 + g_2 )/2, \quad
A = -2\nu_x y,\quad  B_u = -2 + \nu_2, \quad B_d = 2 + \nu_2.
\end{eqnarray}
Let
\begin{eqnarray}\label{eq:negprac19a6}
I_{1,u}  & = & 
\frac{\sqrt{2}\,\sqrt{\pi }\,\left(A^2+B_u^2\right)}{2}+2\,A\,B_u\,{\mathrm{e}}^{-\frac{ g_m^2}{2}}+A^2\, g_m\,{\mathrm{e}}^{-\frac{ g_m^2   }{2}}-\frac{\sqrt{2}\,\sqrt{\pi }\,\mathrm{erf}\left(\frac{\sqrt{2}\, g_m }{2}\right)\,\left(A^2+B_u^2\right)}{2}
\nonumber \\
I_{2,u}  & = & 
-\frac{\nu \,\mathrm{erfc}\left(\frac{\sqrt{2}\, g_m }{2}\right)}{2}
\nonumber \\
I_{1,d}  & = & 
  \frac{\sqrt{2}\,\sqrt{\pi }\,\left(A^2+B_d^2\right)}{2}-2\,A\,B_d\,{\mathrm{e}}^{-\frac{ g_m^2}{2}}-A^2\, g_m \,{\mathrm{e}}^{-\frac{ g_m^2}{2}}+\frac{\sqrt{2}\,\sqrt{\pi }\,\mathrm{erf}\left(\frac{\sqrt{2}\, g_m }{2}\right)\,\left(A^2+B_d^2\right)}{2}
\nonumber \\
I_{2,d}  & = & 
-\nu \,\left(\frac{\mathrm{erfc}\left(\frac{\sqrt{2}\, g_m } {2}\right)}{2}-1\right)
\end{eqnarray}
Then
\begin{eqnarray}\label{eq:negprac19a7}
 f_{1,u,t}(y,\y_1,\nu_x,\nu) 
 & = & I_{2,u} - \frac{I_{1,u}}{4\sqrt{2\pi}(\nu_x+t)} 
\nonumber \\
 f_{2,d,t}(y,\y_1,\nu_x,\nu) 
 & = & I_{2,d} - \frac{I_{1,d}}{4\sqrt{2\pi}(\nu_x+t)}
\nonumber \\
 f_{1,t}(y,\y_1,\nu_x,\nu) & = &  f_{1,d,t}(y,\y_1,\nu_x,\nu)  +  f_{2,d,t}(y,\y_1,\nu_x,\nu)  .
\end{eqnarray}
From (\ref{eq:ex0a9a5}),  (\ref{eq:ex0a9a6}),  (\ref{eq:ham1a0}), (\ref{eq:limlogpartfunsqrta0}), (\ref{eq:corthmsflrdt2eq3a0}), and (\ref{eq:negthmprac1eq2})  one  first observes
\begin{eqnarray}
\xi_{tot}(\delta;\alpha,t) & \triangleq & \mE_{\tilde{G}}\xi_1(\delta) 
   =  (1+t)\lim_{n\rightarrow\infty} \min_{\y_1,\tilde{\y},\z} \max_{\nu,\tilde{\nu}_x}
\cL_1 
\nonumber \\
&  = &   
(1+t) \mE_{\tilde{G}} \lim_{n\rightarrow\infty} \min_{\y_1,\tilde{\y},\z} \max_{\nu,\tilde{\nu}_x}
\lp \tilde{\nu}_x^T\tilde{G}\tilde{\y} +
f(\tilde{\nu}_x,\tilde{\y};\nu,\y_1,\z)  \rp  
\nonumber \\
&  = &  
-(1+t) f_{sq}(\infty)
   =   
    (1+t)\lim_{n\rightarrow\infty}  \mE_{\tilde{G}}  \psi_{rp} 
 \nonumber \\
&  = &  
(1+t) \lim_{n,r\rightarrow\infty} \psi_{rd}(\hat{\p},\hat{\q},\hat{\c}) 
  = (1+t)\lim_{n\rightarrow\infty}  \min_{y,\y_1>0} \max_{\nu_x>0,\nu}
    \bar{\psi}_{rd,1}
 .
\label{eq:finsol1}
\end{eqnarray}
Utilizing (\ref{eq:negprac19a2}) and (\ref{eq:finsol1}) one finds the first lifting level estimate
\begin{eqnarray}
\xi^{(1)}_{tot}(\delta;\alpha,t)     
   = (1+t)\lim_{n\rightarrow\infty}  \min_{y,\y_1>0} \max_{\nu_x>0,\nu}
    \bar{\psi}^{(1)}_{rd,1}
  \rightarrow
(1+t)  \min_{y,\y_1>0} \max_{\nu_x>0,\nu}
\lp f_{1,t}(y,\y_1,\nu_x,\nu) + f_{2,t}(y,\y_1,\nu_x,\nu) \rp 
 ,
\label{eq:finsol2}
\end{eqnarray}
where $f_{1,t}(y,\y_1,\nu_x,\nu) $ and $ f_{2,t}(y,\y_1,\nu_x,\nu) $  are given by
(\ref{eq:negprac19a5})--(\ref{eq:negprac19a7}).

\subsection{Numerical results and discussion}
\label{sec:numres}

A combination of (\ref{eq:ex0a16}) and (\ref{eq:negprac19a5})--(\ref{eq:finsol2})  is sufficient to determine the first lifting level capacity estimate, $\alpha^{(1)}_c(t)$, for any $t>0$. One first recognize that (\ref{eq:negprac19a5})--(\ref{eq:finsol2})  allow to obtain  the first level estimate for $(1+t)\mE_{\tilde{G}}\xi(\delta)$. Keeping in mind (\ref{eq:ex0a16}),  $\alpha^{(1)}_c(t)$ is then determined as the largest $\alpha$ that ensures decreasing monotonicity of $\xi_{tot}(\delta;\alpha,t)$ in $\delta$. Numerical evaluations give the first lifting level capacity estimates shown in Figure \ref{fig:fig1}.  As can be seen, increasing $t$  allows to increase  the capacity from the classical Hopfield-Hebbian AGS estimate $\alpha^{(1)}_c(0)\approx 0.1379$ to $\alpha^{(1)}_c(\infty)\approx 1.07$. These results are also in excellent agreement with existing literature. Namely, the capacity curve in Figure \ref{fig:fig1} and its sigmoidal shape closely follow the corresponding shape obtained in \cite{FachechiAB19}. An excellent observation was made in \cite{FachechiAB19} where presence of sigmoidal shape was recognized as particularly welcome -- essentially allowing for substantial capacity increase with fairly small $t$ values. The same logic applies here. For example, we find $\alpha^{(1)}_c(5)\approx 0.75$ which closely approaches results of \cite{FachechiAB19} (see both panels of Figure 3 therein).

 \begin{figure}[h]
\centering
\centerline{\includegraphics[width=1\linewidth]{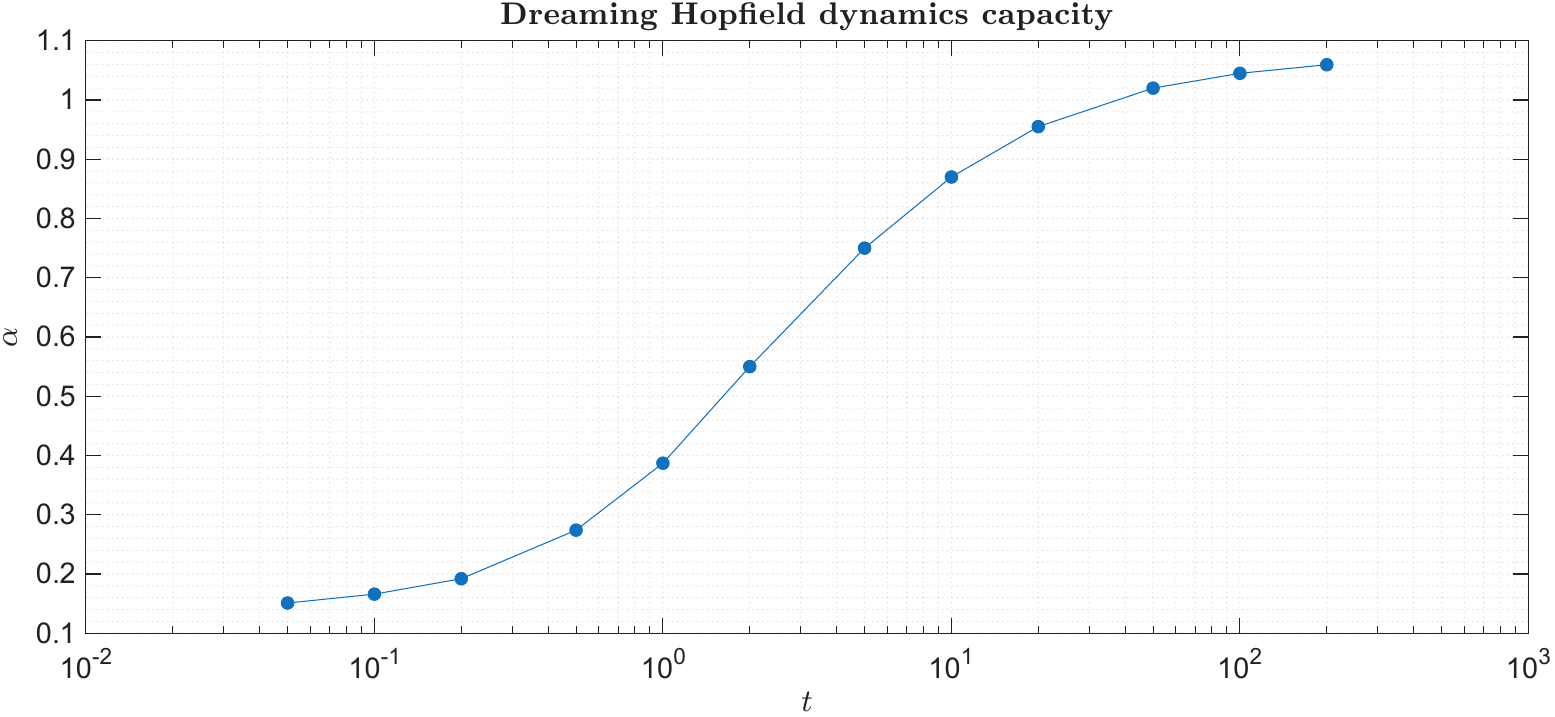}}
\caption{Dreaming Hopfield dynamics capacity -- 1-sfl RDT}
\label{fig:fig1}
\end{figure}

\subsubsection{Large $t$ regime}
\label{sec:larget}

Having capacity above 1 is viewed throughout the literature as somewhat paradoxical. Appearance of such a paradox is typically attributed to the utilization of replica symmetry (RS) ansatz \cite{FachechiAB19,DotTir91,DotYD91}. It is also believed that replica symmetry breaking should introduce necessary corrections. In agreement with such a line of thought, \cite{DotTir91} indeed shows that RS must be broken.

To provide a complementary angle based on the above analysis, we below particularly focus on large $t$ regime and discuss various associated intricacies. For concreteness, we take $t=200$ which is sufficiently large to operate in the regime where our capacity estimate is well above 1. 

In Figure  \ref{fig:fig2}, we first show how changing $\alpha$ impacts $\xi_{tot}$ monotonicity. One first determines the first lifting level capacity estimate $\alpha^{(1)}_c(200)\approx 1.0595$. For such an $\alpha$, $\xi_{tot}(\delta;\alpha,t)$ curve is characterized by the presence of a wide flat region. One then observes that as $\alpha$ moves from slightly below to slightly above critical capacity threshold, $\xi_{tot}(\delta;\alpha,t)$ transitions from being  non-monotonic  to being monotonic. When the curve is non-monotonic a basin of attraction around stored patterns appears which allows for proper retrieval. It is also useful to note how tiny is the range of $\xi_{tot}$ values is. This provides a hint regarding the type of numerical challenges one actually faces when trying to put the above analytical machinery in practical use.

 \begin{figure}[h]
\centering
\centerline{\includegraphics[width=1\linewidth]{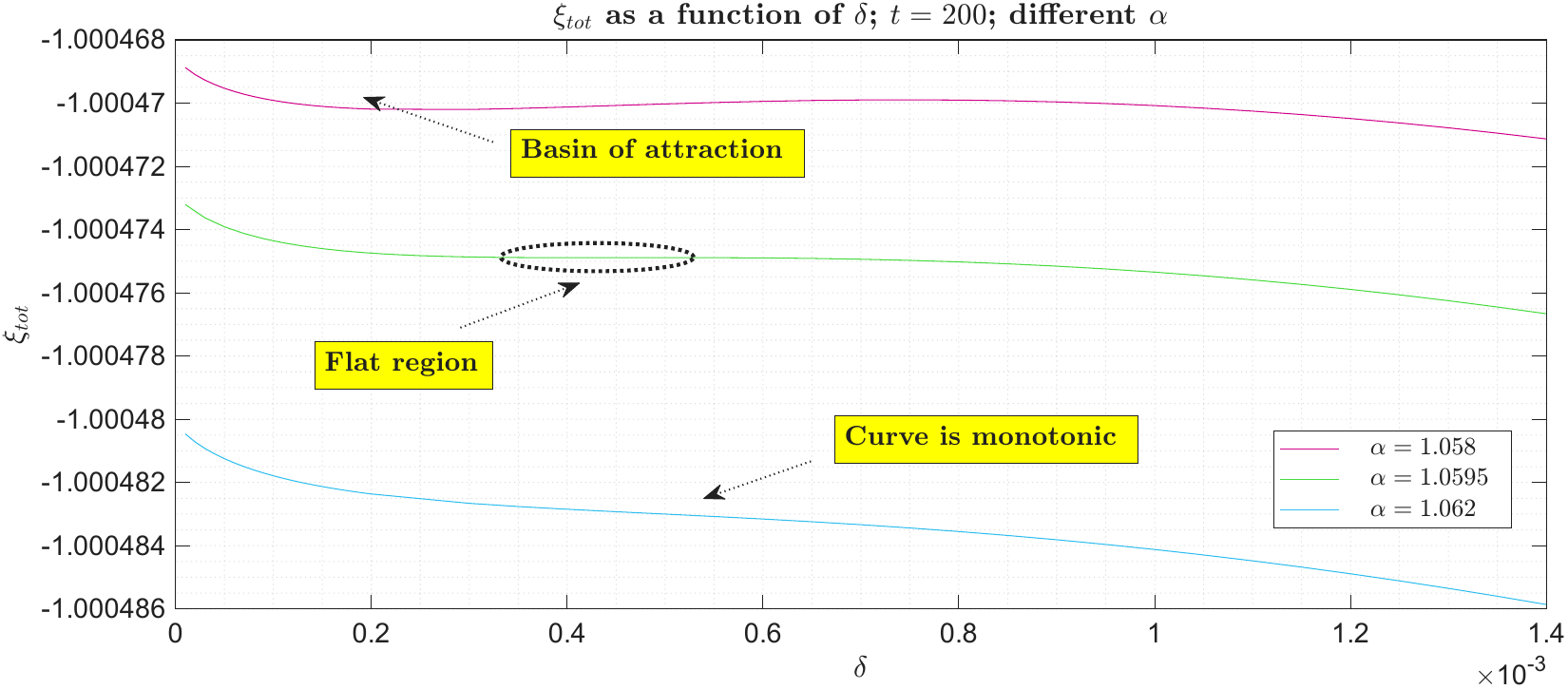}}
\caption{Impact that changing $\alpha$ has on formation of dreaming Hopfield dynamics basin of attraction}
\label{fig:fig2}
\end{figure}
  
In Figure  \ref{fig:fig3} we consider two $\alpha$ values $\alpha=1.04$ and $\alpha=1.05$ that are fairly close but sufficiently below  $\alpha^{(1)}_c(200)\approx 1.0595$. This allows to  zoom in low $\delta$ regime so that the basins of attraction are clearly visible. One also again observes very tiny range of relevant $\xi_{tot}$ values.

 \begin{figure}[h]
\centering
\centerline{\includegraphics[width=1\linewidth]{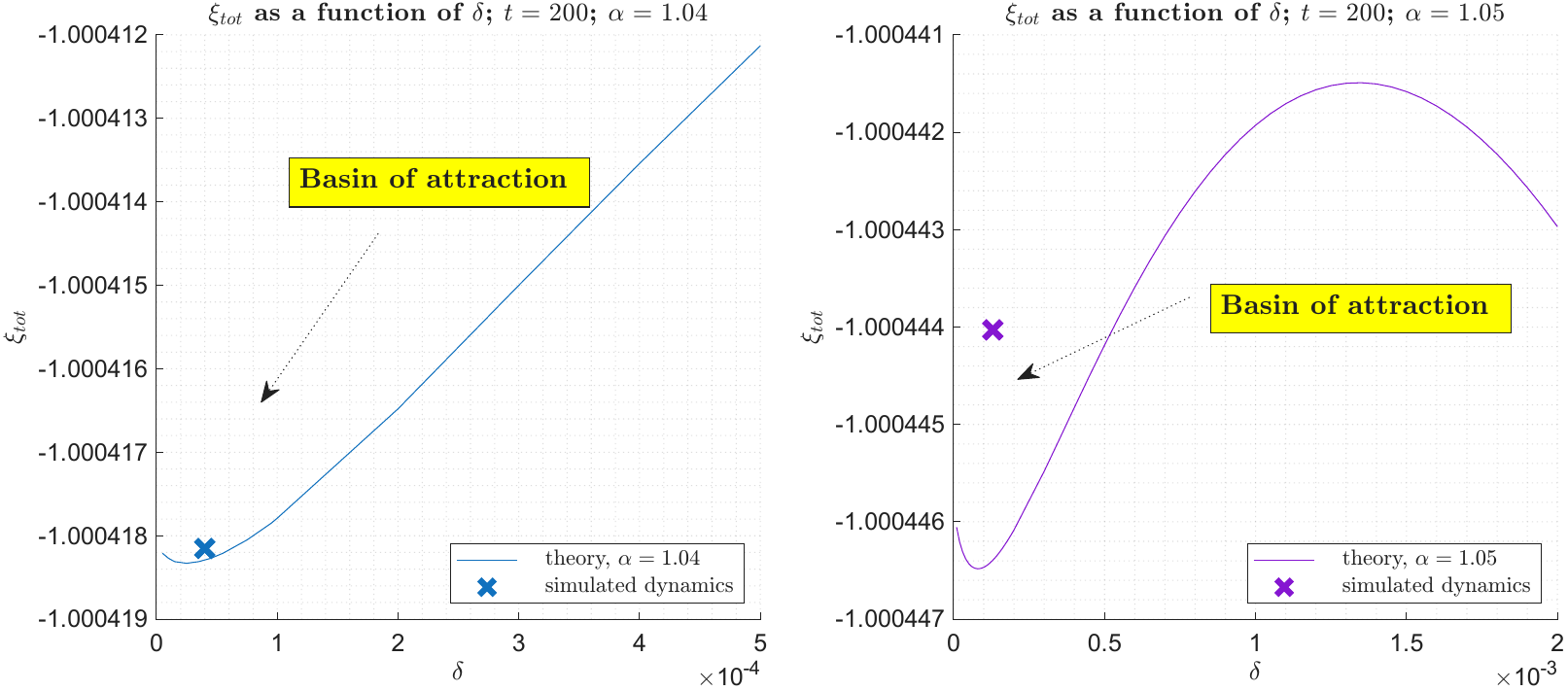}}
\caption{Dreaming Hopfield dynamics basin of attraction -- zoomed in low $\delta$ regime}
\label{fig:fig3}
\end{figure}

\subsubsection{Simulations}
\label{sec:sim}

Sequential dynamics (\ref{eq:ex0a0}) is simulated as well. In all our simulation setups we take $n=4000$.

We first consider small $t=1$ regime to get a preliminary feeling regarding the achieved accuracy of the theoretical predictions. We choose $\alpha=0.372$ which is slightly below first level  predicted capacity ($\alpha_c^{(1)}(1)\approx 0.387$). Dynamics  (\ref{eq:ex0a0}) is started with neuronal state $\x(0)$ that has $0.95$ overlap with one of the stored patterns.  Numerical values for all critical parameters (both theoretical and simulated) are shown in Table \ref{tab:tab1}. To ensure complete conceptual alignment, the theoretical values are obtained taking $\delta=4.15\times 10^{-3}$ which is the simulated dynamics converging point overlap with the targeted pattern. A remarkable theory/simulation agreement with relative error between the two on the order of $\sim 10^{-5}$ is observed. 

\begin{table}[h]
\caption{\textbf{Theory}/\bl{\textbf{simulations}}; $t=1$, $\alpha=0.372$; $\delta=4.15\times 10^{-3}$}\vspace{.1in}
\centering
\def\arraystretch{1.2}
\begin{tabular}{||c||c||c||c||c||}\hline\hline
  $y$                     & $\y_1$    &  $\nu_x$     & $ \nu $    & $\xi^{(1)}_{tot}$  \\ \hline\hline
    $0.1699$/\bl{$0.1696$}                                      & $  -0.4470 $/\bl{$-0.4470$}  & $ 4.5762  $ & $ -0.8963 $ &  $\mathbf{-1.09309}$/\bl{$\mathbf{-1.09302}$}   \\ \hline\hline
  \end{tabular}
\label{tab:tab1}
\end{table}

We also simulated large $t=200$ regime. We considered precisely the two values discussed above $\alpha=1.04$ and $\alpha=1.05$  which are slightly below predicted capacity ($\alpha\approx 1.0595$). Since the predicted basin of attraction is fairly narrow, dynamics  (\ref{eq:ex0a0}) is now started with neuronal state $\x(0)$ that has $0.998$ overlap with one of the stored patterns. Concrete theoretical and simulated values for all critical parameters are shown in Table \ref{tab:tab2} for 
$\alpha=1.04$ and in Table \ref{tab:tab3} for $\alpha=1.05$. As above, to ensure conceptual alignment, the theoretical values are obtained taking $\delta=4\times 10^{-5}$ for $\alpha=1.04$  and  $\delta=1.3\times 10^{-4}$ for $\alpha=1.05$,  which are the corresponding simulated dynamics converging points overlaps with the targeted pattern. The converging points of the dynamics are also superimposed in both panels of Figure \ref{fig:fig3}. We again observe a remarkable theory/simulation agreement. This effectively suggests that basin of attraction (albeit narrow) may exist even for $\alpha=\frac{m}{n}>1$. Recognition that on higher lifting levels the curves given in Figure \ref{fig:fig3} should be even higher for $t>0$ further supports such a suggestion.

\begin{table}[h]
\caption{\textbf{Theory}/\bl{\textbf{simulations}}; $t=200$, $\alpha=1.04$; $\delta=4\times 10^{-5}$}\vspace{.1in}
\centering
\def\arraystretch{1.2}
\begin{tabular}{||c||c||c||c||c||}\hline\hline
  $y$                     & $\y_1$    &  $\nu_x$     & $ \nu $    & $\xi^{(1)}_{tot}$  \\ \hline\hline
    $0.001129$/\bl{$0.001129$}                                      & $-0.004555 $/\bl{$-0.004555$}  & $ 10.7942 $ & $  -0.009099 $ &  $\mathbf{-1.0004183}$/\bl{$\mathbf{-1.0004182}$}   \\ \hline\hline
  \end{tabular}
\label{tab:tab2}
\end{table}

\begin{table}[h]
\caption{\textbf{Theory}/\bl{\textbf{simulations}}; $t=200$, $\alpha=1.05$; $\delta=1.3\times 10^{-4}$}\vspace{.1in}
\centering
\def\arraystretch{1.2}
\begin{tabular}{||c||c||c||c||c||}\hline\hline
  $y$                     & $\y_1$    &  $\nu_x$     & $ \nu $    & $\xi^{(1)}_{tot}$  \\ \hline\hline
    $0.001214$/\bl{$0.001211$}                                      & $ -0.004519 $/\bl{$-0.004520$}  & $ 
     9.8897  $ & $ -0.00903 $ &  $\mathbf{-1.000446}$/\bl{$\mathbf{-1.000444}$}   \\ \hline\hline
  \end{tabular}
\label{tab:tab3}
\end{table}

Finally, Figure \ref{fig:fig4} shows a phase transitional capacity behavior. To that end we consider  $p_{succ}$ -- the ``success'' likelihood -- that the overlap of the dynamics converging point and the targeted pattern is $>0.99$. We have chosen margin $0.99$ to detect even small deviations from predicted basin of attraction as failures. However, taking much smaller margin values works as well since the drop away from basin of attraction is indeed fairly sharp and when one fails to reach it, the overlap with the targeted pattern is often even in $0-0.5$ range. Instead of utilizing $p_{succ}$, one can alternatively average the obtained overlaps as is done, e.g., in \cite{AglMFV26,Stojnichophebnoise26}. Conceptually not much changes. One observes a very sharp phase transition precisely around the theoretical prediction (even though the prediction is obtained on the first level of lifting and for $n\rightarrow \infty$). To be in a complete agreement with the $p_{succ}$ notion, results in Tables \ref{tab:tab2} and  \ref{tab:tab3} are obtained by averaging over those instance success is observed, i.e., where overlap between th converging point and the targeted pattern is $>0.99$.

 \begin{figure}[h]
\centering
\centerline{\includegraphics[width=1\linewidth]{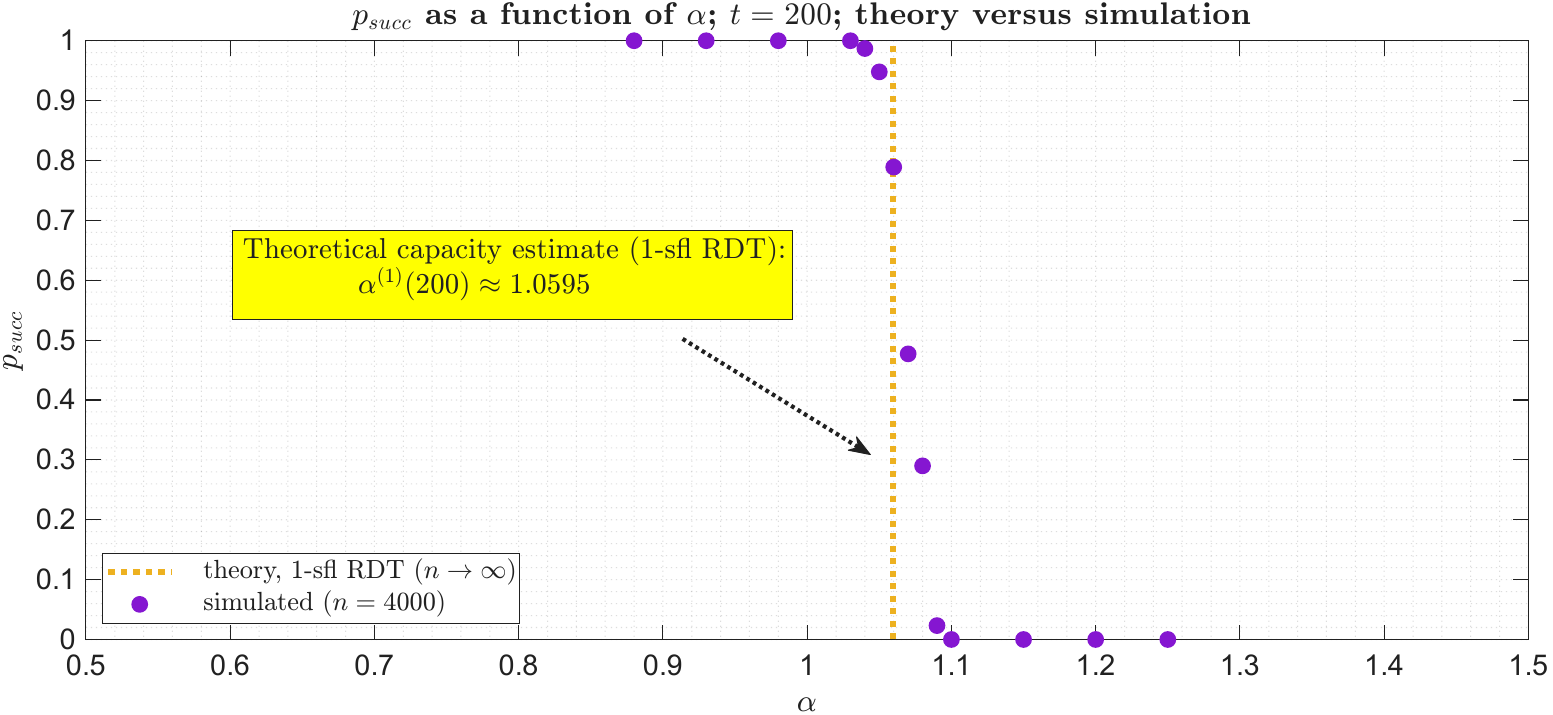}}
\caption{Dreaming Hopfield dynamics capacity sharp phase transition; $t=200$}
\label{fig:fig4}
\end{figure}

\section{Second level of lifting}
\label{sec:seclev}

Results from the previous section are obtained utilizing first level of lifting. In this section we discuss whether they can be substantially improved as one moves to the second level.

\subsection{Analytical implementation}
\label{sec:pracimp2}

For the second level, we rely on Corollary \ref{cor:corsflrdt3} and take $r=2$ with $\hat{\p}_1\rightarrow 1$ and $\hat{\q}_1\rightarrow 1$, $\hat{\p}_{r+1}=\hat{\p}_{3}=\hat{\q}_{r+1}=\hat{\q}_{3}=0$, and $\hat{\c}_{3}\rightarrow 0$. However, in general, $\p_2\neq 0$, $\q_2\neq 0$, and  $\c_2\neq 0$.  Keeping all of this in mind and recalling  (\ref{eq:secl2prac4}), we write
  \begin{eqnarray}\label{eq:secl2prac4}
 f_{2,1}(\nu,y,\z)
 & =  &
 -  \left | 2\z_1 + \nu \bar{\g}_1^{(1)}  \right |
 +  t\lp \y_1\bar{\g}_1^{(1)} +\z_1\rp^2 
 \nonumber \\
   D_1^{(+)} & =  &  
       \min_{\z\in\mR^n} 
\Bigg (\Bigg .  f_{2,1}(\nu,y,\z)
+ \nu_x    \frac{\lp y ( \sqrt{1-\p_2} \h_1^{(2)} + \sqrt{\p_2} \h_1^{(3)}    )  - \z_i \rp^2}{4\gamma_1}  
 \Bigg . \Bigg )
 \nonumber \\
   D_1^{(-)} & =  &  
 \nu_x  y\frac{ \lp \sqrt{1-\q_2}\u_1^{(2,2)}  + \sqrt{\q_2}\u_1^{(2,3)} \rp^2 }{4\gamma_{sq}}  
  .  
   \end{eqnarray}
A combination of (\ref{eq:l2negprac13}) (or (\ref{eq:l2cor3pr5})) and (\ref{eq:secl2prac4}) gives
\begin{align}\label{eq:secnegprac19}
    \bar{\psi}_{rd}^{(2)} 
      & =     
      \frac{\nu_x^2y^2}{2} \lp
  1   -\hat{\p}_{2}\hat{\q}_{2}
\rp \hat{\c}_k
  - \varphi \lp - D_1^{(+)} ,\c\rp  + \alpha \varphi \lp D_1^{(-)},\c\rp  
- y\nu_x\gamma_{sq} + \nu_x\gamma_1 + f_1(\nu,\y_1,y) 
\nonumber \\
       & =     
      \frac{\nu_x^2y^2}{2} \lp
  1   -\hat{\p}_{2}\hat{\q}_{2}
\rp \hat{\c}_k
  - \frac{1}{\c_2} \mE_{{\mathcal U}_{3}}\log \lp \mE_{{\mathcal U}_{2}} 
 e^{  - \c_2 D_1^{(+)} } \rp - \alpha \frac{1}{\c_2} \mE_{{\mathcal U}_{3}}\log \lp \mE_{{\mathcal U}_{2}} 
 e^{  \c_2 D_1^{(-)} } \rp  
 \nonumber 
 \\
& \quad - y\nu_x\gamma_{sq} + \nu_x\gamma_1 + f_1(\nu,\y_1,y) 
  \nonumber 
 \\
&
=
      \frac{\nu_x^2y^2}{2} \lp
  1   -\hat{\p}_{2}\hat{\q}_{2}
\rp \hat{\c}_k
-f^{(2)}_{1,t} + f^{(2)}_{2,1,t} + f^{(2)}_{2,2,t} 
 ,
 \end{align}
where
\begin{eqnarray}
\label{eq:secnegprac19a0}
f^{(2)}_{1,t} & = & \frac{1}{\c_2} \mE_{{\mathcal U}_{3}}\log \lp \mE_{{\mathcal U}_{2}} 
 e^{  - \c_2 D_1^{(+)} } \rp
\nonumber \\
f^{(2)}_{2,1,t} & = & - \alpha \frac{1}{\c_2} \mE_{{\mathcal U}_{3}}\log \lp \mE_{{\mathcal U}_{2}} 
 e^{  \c_2 D_1^{(-)} } \rp  - y\nu_x\gamma_{sq}
\nonumber\\
f^{(2)}_{2,2,t} & = & - \nu(1-2\delta) + \nu_x\gamma_1 + 2\y_1(1-2\delta) + \y_1^2 + y^2 + t\y_1^2 .
\end{eqnarray}
Set
\begin{eqnarray}\label{eq:secnegprac19a4}
\nu_2  =  2\y_1 t  - 2\frac{\nu_x}{4\gamma_1} y\sqrt{\p_2}\h_1^{(3)}  ,\quad  
g_1   =  \frac{-\nu\lp\frac{\nu_x}{4\gamma_1}+t\rp + \nu_2 - 2} {2\frac{\nu_x}{4\gamma_1} y\sqrt{1-\p_2}},\quad  
g_2  =  \frac{-\nu\lp\frac{\nu_x}{4\gamma_1}+t\rp + \nu_2 + 2} {2\frac{\nu_x}{4\gamma_1} y\sqrt{1-\p_2}}, 
 \end{eqnarray}
and
\begin{eqnarray}\label{eq:nsecegprac19a5}
g_m   =   ( g_1 + g_2 )/2, \quad
A = -2\frac{\nu_x}{4\gamma_1} y\sqrt{1-\p_2},\quad  B_u = -2 + \nu_2, \quad B_d = 2 + \nu_2.
\end{eqnarray}
Also, let 
\begin{eqnarray}\label{eq:secnegprac19a5a0}
C = -\c_2/4/(\nu_x/4/\gamma_1+t),\quad 
D =  \c_2\nu_x y^2/4/\gamma_1,\quad  E = \sqrt{1-p}, \quad  F = \h_1^{(3)}\sqrt{p}, 
\end{eqnarray}
and
\begin{eqnarray}\label{eq:secnegprac19a5a1}
y_1(B) & = &2AC( g_m A + B )  + 2D E( g_m E + F ) + g_m \nonumber \\  
y_2 & = &\sqrt{ 2A^2 C + 2D E^2 +1 } \nonumber \\
y_3(B) & =  &2( ABC + DEF  )^2 \nonumber \\
y_4(B) & = &-B^2 C - D F^2 .
\end{eqnarray}
Finally, let
\begin{eqnarray}\label{eq:secnegprac19a6}
I^{(2)}_{1,u}  & = & 
 \frac{1}{2y_2} \mathrm{exp}\lp \frac{y_3(B_u)}{y_2^2} + y_4(B_u) \rp \lp 1 - \mathrm{erf}\lp   y_1(B_u)/\sqrt{2}/y_2 \rp  \rp
 \nonumber \\
I^{(2)}_{1,d}  & = & 
 \frac{1}{2y_2} \mathrm{exp}\lp \frac{y_3(B_d)}{y_2^2} + y_4(B_d) \rp \lp 1 + \mathrm{erf}\lp   y_1(B_d)/\sqrt{2}/y_2 \rp  \rp.
 \end{eqnarray}
Then
\begin{eqnarray}\label{eq:secnegprac19a7}
 f^{(2)}_{1,u,t}(\gamma_1,y,\y_1,\nu_x,\nu) 
 & = & e^{\c_2\nu} I_{1,u}^{(2)} 
\nonumber \\
 f^{(2)}_{1,d,t}(\gamma_1,y,\y_1,\nu_x,\nu) 
 & = & e^{-\c_2\nu} I_{1,d}^{(2)}  .
\nonumber \\
 f^{(2)}_{1,t}(\gamma_1,y,\y_1,\nu_x,\nu) 
& = & 
\frac{1}{\c_2 } \mE_{{\mathcal U}_{3}} \log \lp  f^{(2)}_{1,u,t}(\gamma_1,y,\y_1,\nu_x,\nu) +
 f^{(2)}_{1,d,t}(\gamma_1,y,\y_1,\nu_x,\nu) \rp .
\end{eqnarray}
We also observe 
\begin{eqnarray}
\label{eq:secnegprac19a8}
f^{(2)}_{2,1,t} 
& = & - \alpha \frac{1}{\c_2} \mE_{{\mathcal U}_{3}}\log \lp \mE_{{\mathcal U}_{2}} 
 e^{  \c_2 D_1^{(-)} } \rp  - y\nu_x\gamma_{sq}
\nonumber \\
& = & - \alpha \frac{1}{\c_2} \mE_{{\mathcal U}_{3}}\log \lp \mE_{{\mathcal U}_{2}} 
 e^{  \c_2   \nu_x  y\frac{ \lp \sqrt{1-\q_2}\u_1^{(2,2)}  + \sqrt{\q_2}\u_1^{(2,3)} \rp^2 }{4\gamma_{sq}}     } \rp  - y\nu_x\gamma_{sq}
\nonumber \\
& = & \nu_x y \lp - \frac{\alpha }{\c_2 \nu_x y} \mE_{{\mathcal U}_{3}}\log \lp \mE_{{\mathcal U}_{2}} 
 e^{  \c_2   \nu_x  y\frac{ \lp \sqrt{1-\q_2}\u_1^{(2,2)}  + \sqrt{\q_2}\u_1^{(2,3)} \rp^2 }{4\gamma_{sq}}     } \rp  - \gamma_{sq} \rp
 \nonumber \\
& = & \nu_x y \lp - \gamma_{sq} 
+ \frac{\alpha}{ 2\c_2 \nu_x y} \log\lp 1- \frac{\c_2\nu_x y(1-\q_2)}{ 2\gamma_{sq} } \rp -\frac{\alpha \q_2}{2(2\gamma_{sq} - \c_2\nu_x y(1-\q_2))} 
\rp
 .
\end{eqnarray}
From (\ref{eq:ex0a9a5}),  (\ref{eq:ex0a9a6}),  (\ref{eq:ham1a0}), (\ref{eq:limlogpartfunsqrta0}), (\ref{eq:corthmsflrdt2eq3a0}), and (\ref{eq:l2negthmprac1eq2}) , we obtain the following analogue to 
(\ref{eq:finsol1})
\begin{eqnarray}
\xi_{tot}(\delta;\alpha,t)  \triangleq  \mE_{\tilde{G}}\xi_1(\delta) 
  =   \min_{\gamma_1,y,\y_1>0} \max_{\gamma_{sq}\nu_x>0,\nu}
    \bar{\psi}_{rd}
 .
\label{eq:secfinsol1}
\end{eqnarray}
Additional combination of (\ref{eq:secnegprac19}) and (\ref{eq:secfinsol1}) gives the second lifting level estimate
\begin{eqnarray}
\xi^{(2)}_{tot}(\delta;\alpha,t)     
  & =  & (1+t)  \min_{\gamma)1,y,\y_1>0} \max_{\gamma_{sq}\nu_x>0,\nu}
    \bar{\psi}^{(2)}_{rd}
\nonumber \\
&  = &
(1+t)  \min_{\gamma_1,y,\y_1>0} \max_{\gamma_{sq},\nu_x>0,\nu}
\lp       \frac{\nu_x^2y^2}{2} \lp
  1   -\hat{\p}_{2}\hat{\q}_{2}
\rp \hat{\c}_k
-f^{(2)}_{1,t} + f^{(2)}_{2,1,t} + f^{(2)}_{2,2,t} 
 \rp 
 ,
\label{eq:secfinsol2}
\end{eqnarray}
where $f_{1,t}^{(2)} $, $ f_{2,1,t}^{(2)} $, and  $ f_{2,2,t}^{(2)} $  are given by
 (\ref{eq:secnegprac19a7}), (\ref{eq:secnegprac19a8}), and (\ref{eq:secnegprac19a0}), respectively.

\subsection{Numerical results}
\label{sec:numres}

A combination of (\ref{eq:ex0a16}) and  (\ref{eq:secfinsol2})  is in principle sufficient to determine the second level capacity estimate, $\alpha^{(2)}_c(t)$, for any $t>0$. One basically follows the same logic utilized on the first level and observes that (\ref{eq:secfinsol2})  allows to obtain  the second level estimate for $(1+t)\mE_{\tilde{G}}\xi(\delta)$. Relying on (\ref{eq:ex0a16}),  $\alpha^{(2)}_c(t)$ is then determined as the largest $\alpha$ that ensures decreasing monotonicity of $\xi_{tot}(\delta;\alpha,t)$ in $\delta$. 

The associated numerical evaluations are now much more challenging. To get a feeling what kind of difference/improvement one might expect on higher levels, we conducted them for the canonical $t=0$ case that corresponds to classical Hopfield-Hebbian dynamics. The obtained results for $\alpha=0.138186$ (the second level capacity estiamte obtained in \cite{Stojnichebhop24}) are shown in Figure  \ref{fig:fig5}. As can be seen, the relative $\xi_{tot}$  improvement is on the order of $\sim 10^{-5}$ and results in relative capacity increase on the order of $\sim 10^{-4}$ (from $\alpha_c^{(1)}\approx 0.1379$ to $\alpha_c^{(2)}\approx 0.1382$).  This effectively suggests that not much of practically relevant corrections might be expected on higher lifting levels, thereby rendering the first level estimates as likely fairly close to the true capacity values. Consequently, pursuit of higher lifting levels does not seem as overly necessary.

\begin{figure}[h]
\centering
\centerline{\includegraphics[width=1\linewidth]{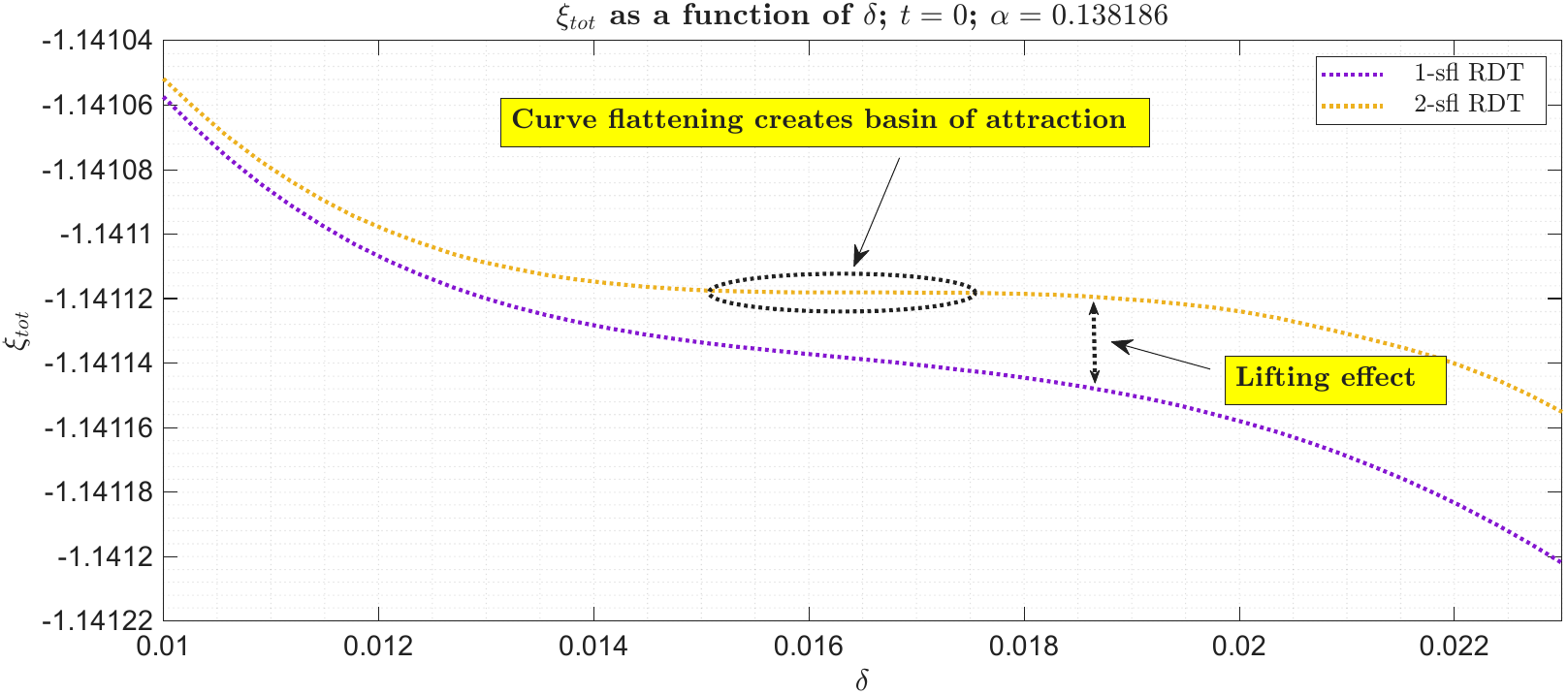}}
\caption{Lifting effect allows to increase capacity from $\alpha_c^{(1)}(0)\approx 0.1379$ to  $\alpha_c^{(2)}(0)\approx 0.138186$}
\label{fig:fig5}
\end{figure}

\section{Conclusion}
\label{sec:conc}

In recent years a strong effort has been put forth to improve on the classical $\alpha\approx 0.14$ Hopfield-Hebbian dynamics capacity \cite{Hop82}. In this paper we focus on a particularly successful group of related so-called dreaming Hopfield models characterized by a modification of the coupling matrix via inverse of a regularized appropriately scaled pattern correlation matrix  \cite{FachechiAB19,AgliariABF19,Dotsenko95,DotTir91,DotYD91}. They interpolate between the standard Hopfield-Hebbian and fully sleeping/dreaming ones with a single parameter $t>0$  controlling the interpolation.

We develop a general RDT based framework to analyze retrieval dynamics of these models and obtain for any $t>0$ capacity estimates in close agreement with those from \cite{FachechiAB19,AgliariABF19,DotYD91}, where the so-called replica-symmetry (RS) ansatz was used. Our theoretical predictions are supplemented with numerical simulations and a remarkable agreement between the two is observed for any $t$ already for moderately small problem dimensions ($n=4000$). More concretely, we demonstrate that simulated values of key RDT parameters are typically within a relative error $\sim 10^{-5}$ from their theoretical counterparts obtained on the first level of RDT lifting, effectively rendering numerical implementations of higher lifting levels as likely unnecessary. 

We also particularly discuss two critical regimes: (\emph{i}) $t\rightarrow 0$  and (\emph{ii}) $t\rightarrow \infty$. For $t\rightarrow 0$ (which relates to classical Hopfield-Hebian awake dynamics), we implement challenging second lifting level numerical evaluations and obtain capacity estimate $\alpha\approx 0.1382$, thereby fully matching results of \cite{Stojnichebhop24,SteKuh94} and confirming that corrections on higher lifting levels are likely minimal. For $t\rightarrow \infty$, we emulate it by taking $t=200$ and uncover that a probabilistic capacity modification exhibits a very sharp numerical phase transition around $\alpha\approx 1.06$. Perhaps counter-intuitively, this very well agrees with the first lifting level RDT estimate $\alpha\approx 1.0595$ and suggest that basins of attraction (albeit smaller) may exist even for $\alpha > 1$.

\begin{singlespace}
\bibliographystyle{plain}
\bibliography{nflgscompyxRefs}
\end{singlespace}


\end{document}